\documentclass{article}
\usepackage{iclr2027_conference,times}
\iclrfinalcopy

\usepackage{amsmath,amsfonts,bm}

\def\eqref#1{equation~\ref{#1}}

\def\1{\bm{1}}

\DeclareMathAlphabet{\mathsfit}{\encodingdefault}{\sfdefault}{m}{sl}
\SetMathAlphabet{\mathsfit}{bold}{\encodingdefault}{\sfdefault}{bx}{n}

\usepackage[most]{tcolorbox}
\usepackage{xcolor}
\usetikzlibrary{arrows.meta,positioning,fit}

\definecolor{cqbg}{RGB}{232,244,247}
\definecolor{cqframe}{RGB}{63,125,146}
\definecolor{bestword}{RGB}{52,138,167}
\definecolor{secondword}{RGB}{200,85,150}
\definecolor{thirdword}{RGB}{184,134,11}
\newtcolorbox{centralquestion}{
    enhanced,
    halign=center,
    colback=cqbg,
    colframe=cqframe,
    boxrule=0.7pt,
    arc=2.5mm,
    left=5mm,
    right=5mm,
    top=2.6mm,
    bottom=2.6mm,
    before skip=10pt,
    after skip=10pt,
    fuzzy shadow={0mm}{-0.9mm}{0mm}{0.15mm}{cqframe!30}
}

\usepackage{hyperref}
\usepackage{url}
\usepackage{booktabs}
\usepackage{colortbl}
\usepackage{float}
\usepackage{multirow}
\usepackage{graphicx}
\usepackage{amssymb}
\usepackage{amsmath}
\usepackage{marvosym}

\providecommand{\revisionmode}{0}
\newif\ifshowrevisions
\ifnum\revisionmode=1 \showrevisionstrue\fi
\newcommand{\rev}[1]{\ifshowrevisions{\color{blue}#1}\else#1\fi}
\newcommand{\revon}{\ifshowrevisions\color{blue}\fi}

\newcommand{\doi}[1]{\href{https://doi.org/#1}{#1}}
\title{Many Steps, One Pass: Latent Trajectory Simulation for Efficient LiDAR Scene Completion}

\author{%
  Duoyou Chen$^{1,2}$, Qianqian Xu$^{3(\text{\Letter})}$, Shilong Bao$^{3}$, Zhiyong Yang$^{4}$, and Qingming Huang$^{4,3(\text{\Letter})}$ \\[4pt]
  {\normalfont $^{1}$\,Institute of Information Engineering, Chinese Academy of Sciences, Beijing, China} \\
  {\normalfont \texttt{chandery1112@163.com}} \\
  {\normalfont $^{2}$\,School of Cyber Security, University of Chinese Academy of Sciences, Beijing, China} \\
  {\normalfont $^{3}$\,State Key Laboratory of AI Safety, Institute of Computing Technology,} \\
  {\normalfont \hspace*{0.55em}Chinese Academy of Sciences, Beijing, China} \\
  {\normalfont $^{4}$\,School of Computer Science and Technology, University of Chinese Academy of Sciences, Beijing, China} \\
  {\normalfont \texttt{qmhuang@ucas.ac.cn}}
}

\makeatletter
\renewcommand{\bibsection}{}
\makeatother

\begin{document}

\maketitle

\begin{abstract}
    Diffusion-based LiDAR scene completion unlocks the potential to transform sparse scans into rich, detailed 3D geometry. However, traditional iterative denoising requires invoking the full denoising backbone at every step, burdening inference with substantial computational cost. While some distillation methods aims to streamline this process, most of which reduces the nuanced evolution of reconstruction to a single endpoint, discarding the valuable intermediate states. To achieve a better trade-off between accuracy and efficiency, we introduce \emph{LiTE} (\textbf{Li}DAR \textbf{T}rajectory \textbf{E}volution), which performs multiple teacher-aligned latent updates at a deep feature interface within each student transition, decoupling internal geometric evolution from repeated full-backbone evaluation. Within this framework, we propose Visibility-Conditioned Latent Transport (VCLT) to execute these latent updates while maintaining robust local scan conditioning as the trajectory unfolds; it dynamically updates scan-to-point correspondences at the feature level and leverages sensor-ray visibility to precisely guide geometric refinement. \rev{Experiments on SemanticKITTI and KITTI-360 show that LiTE achieves the best Chamfer distance and JSD among few-step distillation methods, while reducing denoising time by $15\times$ relative to the 50-step LiDiff teacher and by $2.8\times$ relative to 8-step ScoreLiDAR.}
    Code and the trained model are available at \url{https://github.com/Chandery/LiTE-LiDAR-Trajectory-Evolution}.
\end{abstract}

\begin{figure}[H]
  \centering
  \setlength{\parskip}{0pt}
  \vspace{-8pt}
  \includegraphics[width=\linewidth]{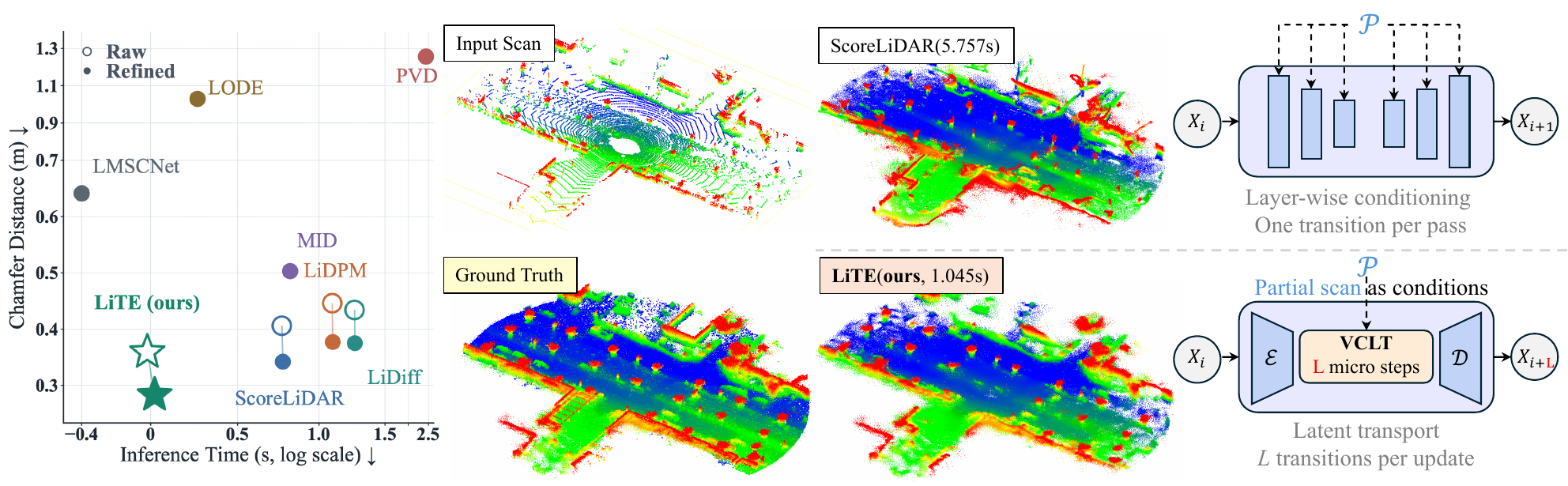}\par
  \nointerlineskip
  \setlength{\abovecaptionskip}{2pt}
  \setlength{\belowcaptionskip}{0pt}
  \caption{Overview of LiTE. The left panel compares Chamfer distance against
  inference time, distinguishing raw outputs from refined ones; points closer
  to the \textbf{lower-left corner} indicate better quality and faster inference. The
  middle panel shows
  qualitative completions for the input scan, ground truth, ScoreLiDAR, and
  LiTE. The right panel contrasts layer-wise conditioning, which performs one
  transition per backbone pass, with LiTE, which inserts VCLT between the
  encoder and decoder to execute $L$ teacher-aligned micro steps in one pass.}
  \label{fig:intro-banner}
\end{figure}

\section{Introduction}
LiDAR scene completion aims to reconstruct missing scene geometry from sparse observations. By recovering unobserved regions, it provides a more complete representation for downstream perception and planning~\citep{sscnet,lmscnet,mid}. Recent diffusion-based approaches have demonstrated promising performance by progressively denoising point sets conditioned on the observed scan, yielding detailed outdoor scene geometry~\citep{lidiff,lidpm}. In particular, LiDiff~\citep{lidiff} incorporates local scan features by associating generated points with nearby observations during denoising. However, its iterative denoising process incurs substantial inference latency, limiting the practical efficiency of diffusion-based LiDAR completion. This has sparked growing interest in accelerating diffusion-based LiDAR completion while retaining geometric fidelity.

Among existing approaches to diffusion acceleration, model distillation has proven effective in reducing iterative generation to only a few denoising steps~\citep{progressivedistillation,consistencymodels,ctm}. CTM~\citep{ctm} already provides a parameterization for transitions over arbitrary time intervals. ScoreLiDAR~\citep{scorelidar} brings this idea to LiDAR scene completion by distilling a pretrained LiDiff model~\citep{lidiff} into a few-step student. However, its distillation objective primarily transfers teacher knowledge through the completed output, without explicitly modeling the intermediate geometric states along LiDiff's denoising process. For LiDAR completion, these intermediate states are particularly important because point motion continuously changes the spatial relationship between generated geometry and the observed scan. Building on arbitrary-time transition parameterization, LiTE focuses on how a long transition is executed internally: instead of representing it only through its output, it evolves geometry-carrying latent query states, supervises them with intermediate teacher states, and updates scan conditioning as the queries move. The key distinction is therefore the internal realization of a long transition, rather than long-transition prediction alone. We therefore ask the following question:

\begin{centralquestion}
Can a long student transition preserve and execute multi-step trajectory evolution within one backbone evaluation, while maintaining geometric fidelity?
\end{centralquestion}

In search of an answer, we propose \emph{LiTE} (\textbf{Li}DAR \textbf{T}rajectory \textbf{E}volution), which executes each long student transition as latent trajectory simulation. Rather than predicting only its endpoint, LiTE evolves teacher-aligned latent query states at a deep U-Net interface. Transition consistency and teacher-state supervision train this internal trajectory, while ground-truth alignment anchors the terminal prediction. To execute these updates without repeated backbone evaluation, Visibility-Conditioned Latent Transport (VCLT) recurrently transports the latent state through multiple teacher-aligned micro steps while the surrounding encoder and decoder are evaluated once. At each micro step, VCLT refreshes scan-to-point correspondences and uses sensor-ray visibility to route local versus global motion, suppressing misleading guidance from occluded returns. Terminal structural supervision acts as an auxiliary constraint on the final spatial distribution and local geometry.

We conduct comparative experiments on SemanticKITTI and
KITTI-360~\citep{semantickitti,kitti360}, together with ablation studies of
our key components. As shown in Figure~\ref{fig:intro-banner}, LiTE
improves completion quality over representative baselines while using fewer
full backbone evaluations\rev{. Under a consistent timing protocol on
SemanticKITTI, it reduces denoising time by $15\times$ relative to the 50-step
LiDiff teacher and by $2.8\times$ relative to 8-step ScoreLiDAR ($4.5\times$
and $1.4\times$ end-to-end, where shared CPU preprocessing dominates).} Together, these results show
that LiTE decouples multi-step trajectory evolution from repeated backbone
evaluation while preserving completion quality and improving it over
representative baselines. \rev{As a teacher-based trajectory distillation framework, LiTE accelerates a
given generative teacher and also transfers to a stronger flow-matching
teacher.}

Our main contributions are summarized as follows:
\begin{itemize}
  \item \textbf{Teacher-aligned latent execution in one forward pass.} We formulate efficient LiDAR
  completion as latent trajectory simulation, executing multiple teacher-aligned
  latent updates within a single student forward pass and decoupling internal
  geometric evolution from repeated full-backbone evaluation.
  \item \textbf{Visibility-conditioned latent transport.} We develop VCLT to maintain geometric
  conditioning along the simulated latent trajectory by updating scan-to-point
  associations as the latent state evolves and regulating local observation-driven
  motion through sensor-ray visibility. Terminal structural supervision provides an
  auxiliary constraint on the spatial distribution and local geometry of the final completion.
  \item \textbf{Strong quality–efficiency trade-off.} \rev{Distilled on only 1,000 scans (5.2\% of the SemanticKITTI training set)} for 20 epochs, one checkpoint trained on SemanticKITTI is evaluated directly on both SemanticKITTI and KITTI-360, without dataset-specific retraining or checkpoint selection. It supports multiple inference depths without retraining\rev{, reduces denoising time by $15\times$ and $2.8\times$ relative to the 50-step LiDiff teacher and 8-step ScoreLiDAR on SemanticKITTI, and achieves the best CD and JSD among few-step distillation methods. Applied to a LiFlow teacher, it yields a four-step student that surpasses the teacher.}
\end{itemize}

\section{The LiTE Framework}

\subsection{Overview and formulation}
\label{sec:overview}

Let $P\in\mathbb{R}^{N_p\times3}$ be a partial scan and
$Y\in\mathbb{R}^{N\times3}$ its complete scene. A conditional diffusion teacher recovers geometry through repeated denoising updates,
\begin{equation}
X_{i+1}=\mathcal{A}_i\!\left(X_i,D_\phi(X_i,\tau_i;P)\right),
\qquad i=0,\ldots,M-1,
\label{eq:teacher-sampling}
\end{equation}
where $D_\phi$ is the denoiser, $\mathcal{A}_i$ the sampling update, and
$\tau_0>\cdots>\tau_M=0$.

Given a pretrained LiDiff teacher~\citep{lidiff}, our goal is to convert it into an efficient student, rather than training a new model from scratch. Following CTM~\citep{ctm}, we parameterize student transitions \(F_\theta(X,t,s;P)\), \(s\leq t\), over arbitrary teacher-time intervals. An endpoint-only realization of these intervals, however, does not explicitly preserve the intermediate geometric evolution along the teacher trajectory. LiTE therefore focuses on the internal execution of each transition, evolving its latent query state through teacher-aligned micro-steps while the surrounding backbone is evaluated once.

\begin{figure}[tbp]
  \centering
  \setlength{\parskip}{0pt}
  \setlength{\abovecaptionskip}{4pt}
  \setlength{\belowcaptionskip}{0pt}
  \includegraphics[width=\linewidth]{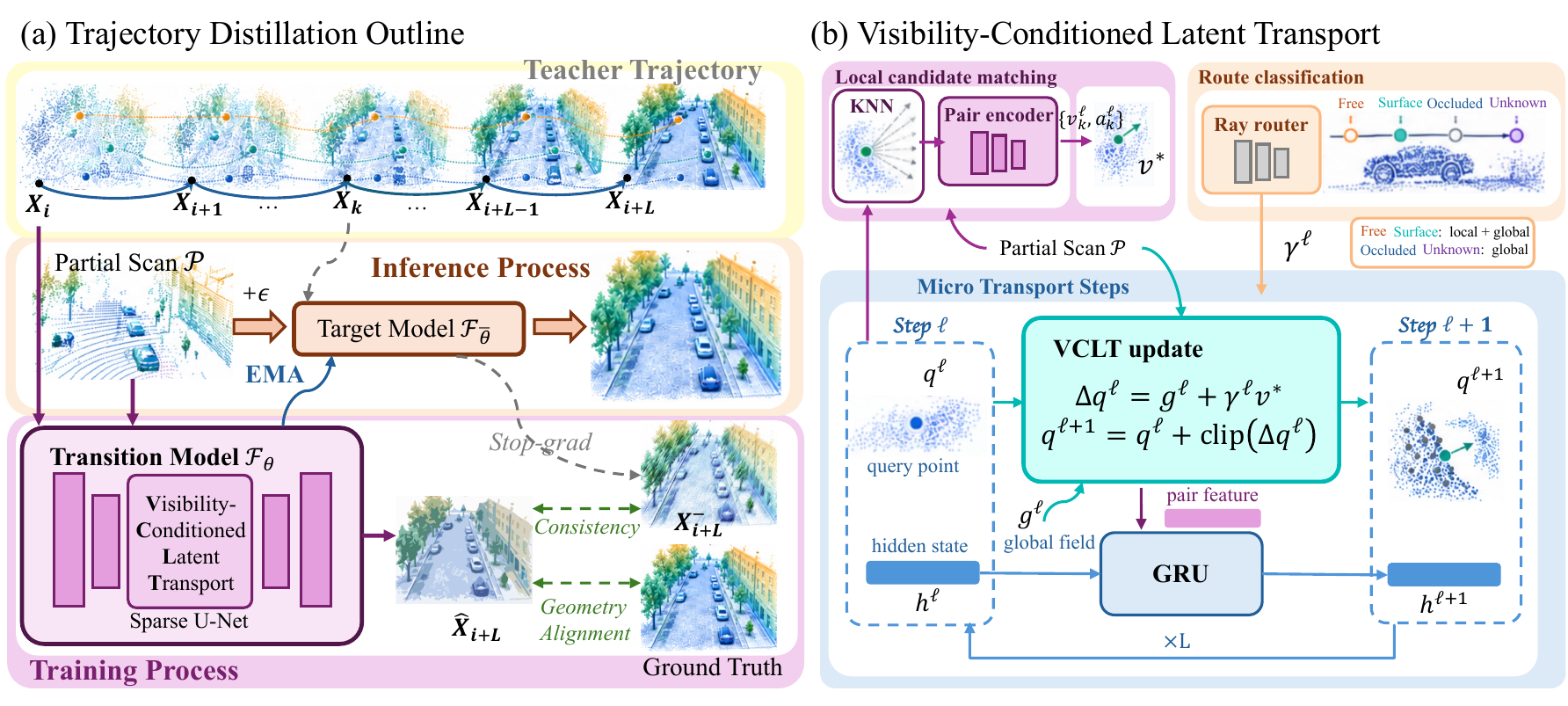}\par
  \nointerlineskip
  \caption{LiTE. (a) A sparse U-Net trains long transitions with teacher
  trajectory supervision and terminal geometry constraints. (b) VCLT executes
  the internal micro steps, refreshing candidate matches and ray routes at each
  step,
  combines gated local motion with a global field, and propagates a GRU hidden
  state. The EMA model is used at inference.}
  \label{fig:method-overview}
\end{figure}

Figure \ref{fig:method-overview} summarizes our solution. Figure \ref{fig:method-overview}(a) shows how LiTE trains long student transitions along the teacher trajectory. To execute the skipped evolution, LiTE performs teacher-aligned latent micro-steps at a deep U-Net interface, as illustrated in Figure \ref{fig:method-overview}(b). The encoder and decoder are evaluated once per student transition; the intermediate trajectory is instead simulated through lightweight latent updates at the shared deep interface. We refer to this design as latent trajectory simulation. As the latent point state evolves, its relationship with the observed scan changes, so previously established scan-to-point associations can become unreliable. Recomputing correspondences by proximity alone does not fully resolve this issue because an occluded point may be closest to a foreground return. We therefore introduce Visibility-Conditioned Latent Transport (VCLT) to update local correspondences along the latent trajectory and regulate their geometric guidance using sensor-ray visibility. The following subsections detail each component of LiTE.

\subsection{Long-Transition Distillation}
\label{sec:loss-consistency}

We first define the endpoint and consistency supervision that transfers teacher trajectory information to each long student transition. Figure~\ref{fig:method-overview}(a) summarizes this teacher-trajectory supervision and terminal alignment. Given states sampled from the same recorded teacher trajectory, the student is trained to reach a consistent destination from different starting states while remaining anchored to the corresponding LiDiff endpoint. The internal micro-step execution and its intermediate supervision are introduced in Section~\ref{sec:loss-vclt}.

\paragraph{Transition parameterization.}
A sparse U-Net predicts a transition displacement $\Delta_\theta(X,t,s;P)$, conditioned on both the starting time \(t\) and destination time \(s\). Following CTM~\citep{ctm}, for $s<t$, we parameterize

\begin{equation}
F_\theta(X,t,s;P)
=X+(1-\rho_{t,s})\Delta_\theta(X,t,s;P),
\qquad \rho_{t,s}=\frac{\sigma_s}{\sigma_t},
\label{eq:ctm-transition}
\end{equation}
with $F_\theta(X,t,t;P)=X$, where \(\sigma_t\) follows the teacher noise schedule. This parameterization allows a single student model to represent transitions of different temporal spans.

\paragraph{EMA endpoint consistency.} To make long transitions consistent across different starting states, we sample $i<k\leq j$ from the same teacher trajectory, with $\tau_i>\tau_k\geq\tau_j$. The online model maps the earlier state \(X_i\) to the destination time \(\tau_j\), while an EMA copy starts from \(X_k\) and provides a stop-gradient target at the same destination:

\begin{equation}
\widehat X_j=F_{\textcolor[rgb]{0.12,0.38,0.75}{\theta}}(X_i,\tau_i,\tau_j;P),\qquad
X_j^-=\operatorname{sg}\!\left[
F_{\textcolor[rgb]{0.52,0.22,0.68}{\bar\theta}}(X_k,\tau_k,\tau_j;P)\right],
\label{eq:triplet-target}
\end{equation}
When $k=j$ the identity boundary reduces $X_j^-$ to the teacher state $X_j$.

The LiDiff trajectory preserves particle identities, allowing the predicted endpoint to be compared with the destination of each source particle. Particle-wise alignment alone, however, does not distinguish unsupported predictions from uncovered target regions. We therefore combine three complementary terms for a prediction \(A\) and destination \(B\):
\begin{equation}
\mathcal{S}_{\boldsymbol\alpha}(A,B)
=\alpha_{\mathrm{a}}\underbrace{\ell_{\mathrm{H}}(A,B)}_{
\substack{\text{particle-aligned}\\\text{endpoint loss}}}
+\alpha_{\mathrm{p}}\underbrace{\ell_{\mathrm{H}}(A,\operatorname{NN}(A,B))}_{
\substack{\text{prediction-to-target}\\\text{proximity}}}
+\alpha_{\mathrm{c}}\underbrace{\ell_{\mathrm{H}}(\operatorname{NN}(B,A),B)}_{
\substack{\text{target-to-prediction}\\\text{coverage}}},
\label{eq:hybrid-cloud}
\end{equation}

where $\ell_{\mathrm{H}}$ is the smooth $L_1$ loss and
$\operatorname{NN}(A,B)$ assigns each point in $A$ its nearest neighbor in $B$.
Nearest-neighbor assignments retain gradients for the selected prediction
coordinates. With component weights $\boldsymbol\lambda^{\mathrm{agreement}}$,
the EMA agreement loss is
$\mathcal{L}_{\mathrm{agreement}}=
\mathcal{S}_{\boldsymbol\lambda^{\mathrm{agreement}}}(\widehat X_j,X_j^-)$.

\paragraph{Direct teacher supervision.}
The EMA target changes throughout training and may deviate from the recorded teacher trajectory. We therefore additionally supervise the prediction
against the fixed teacher state $X_j$ using the same point-set objective,
augmented by agreement with teacher displacement directions and magnitudes.
This defines $\mathcal{L}_{\mathrm{teacher}}$ and anchors the learned transition
to the recorded trajectory. Together, EMA agreement and direct teacher supervision define the trajectory
consistency objective
$\mathcal{L}_{\mathrm{consistency}}
=\lambda_{\mathrm{agreement}}\mathcal{L}_{\mathrm{agreement}}
+\lambda_{\mathrm{teacher}}\mathcal{L}_{\mathrm{teacher}}
+\lambda_{\mathrm{endpoint}}\mathcal{L}_{\mathrm{endpoint}}$.

For terminal transitions, the same hybrid-cloud objective against complete scene
$Y$ is included as $\mathcal{L}_{\mathrm{endpoint}}$ in
$\mathcal{L}_{\mathrm{consistency}}$, constraining proximity and coverage;
structural losses handle higher-order spatial distribution and local geometry.

\subsection{Visibility-Conditioned Latent Transport}
\label{sec:loss-vclt}
VCLT is LiTE's mechanism for executing the internal latent trajectory introduced in Section~\ref{sec:overview}. Figure~\ref{fig:method-overview}(b) illustrates how the latent query state is recurrently transported while candidate matches and ray routes are refreshed. For a long transition from \(X_i\) to \(X_j\), VCLT performs \(L=j-i\) teacher-aligned micro-steps at a deep U-Net interface before the bottleneck; we refer to $L$ as the transition's interval span. Across different numbers of outer transitions, this teacher-aligned micro-step count remains fixed; the transitions only repartition the same total workload. The encoder and decoder are evaluated once for the entire student transition, while VCLT evolves the internal query state across the \(L\) teacher intervals through lightweight recurrent transport. At each micro-step \(\ell\), \(q^{(\ell)}\) denotes the current query location and \(h^{(\ell)}\) the hidden state that carries trajectory history.

At the deep interface, each query $q_m^{(0)}$ is a sparse feature-token
location whose feature initializes $h_m^{(0)}$. VCLT moves these matching
locations and recurrent states while the sparse tensor lattice remains fixed.
For source particle $x_{i,n}$, let
$\pi(n)=\arg\min_m\|x_{i,n}-q_m^{(0)}\|_2$; its lifted position is
\begin{equation}
\widehat{x}^{(\ell)}_n=x_{i,n}+q^{(\ell)}_{\pi(n)}-q^{(0)}_{\pi(n)}.
\label{eq:query-lift}
\end{equation}
The displacement supplies particle-level supervision, while $h^{(L)}$ returns
to the fixed bottleneck feature stream for decoding.
\rev{Within a transition, the queries and hidden states are updated $L$
times, the intermediate clouds $\widehat{X}^{\ell}$ are built only during
training for comparison with teacher states, and the decoder runs once on the
final latent state. At inference, each query position serves as a lookup point from which
scan candidates and visibility are retrieved again at every micro-step, while
its hidden state remains on its lattice site.}

\paragraph{Visibility-conditioned ray routing.}
At each micro-step, VCLT first evaluates whether local scan evidence is geometrically valid for the current query state. We project $P$ to a spherical range image and keep the nearest observed range
$r^*$ on each valid ray. For a query $q^{(\ell)}$ with range
$r=\lVert q^{(\ell)}\rVert_2$, let $d=r-r^*$.  A margin $m$ and temperature
$\eta$ produce soft free and occluded weights
\begin{equation}
w_{\mathrm{free}}=\sigma\!\left(\frac{-d-m}{\eta}\right),\quad
w_{\mathrm{occ}}=\sigma\!\left(\frac{d-m}{\eta}\right),\quad
w_{\mathrm{surf}}=(1-w_{\mathrm{free}})(1-w_{\mathrm{occ}}),
\label{eq:ray-router}
\end{equation}
The weights are normalized after masking invalid rays, while queries without valid rays are assigned $w_{\mathrm{unk}}=1$.  Free space queries also obtain an outward cue
$u=(r^*-r)_+q^{(\ell)}/r$, which is clipped to a bounded range.

These visibility states determine how local observations contribute to point motion. Surface and free-space queries can exploit local scan evidence together with the global motion field, whereas occluded and unknown queries rely primarily on the global field to avoid attraction toward foreground surfaces.

\paragraph{Visibility-conditioned latent update.}
Given the current query $q^{(\ell)}$, VCLT retrieves its \(K\) nearest encoded scan candidates. A pair encoder scores these candidates and predicts local displacements \(v_k^{(\ell)}\) using scan features, relative geometry, hidden state, visibility information, and the current teacher interval. Let \(k_\ell^\ast\) denote the selected candidate. In parallel, a candidate-independent global motion \(g^{(\ell)}\) is predicted from query history and pooled scan context. We define the local guidance weight as
$\gamma^{(\ell)}=w_{\mathrm{surf}}^{(\ell)}+w_{\mathrm{free}}^{(\ell)}$. The query state is updated by

\begin{equation}
q^{(\ell+1)}=q^{(\ell)}+
\operatorname{clip}\!\left(
g^{(\ell)}+\gamma^{(\ell)}v_{k_\ell^*}^{(\ell)}\right).
\label{eq:recurrent-update}
\end{equation}
This update combines a global trajectory prior with visibility-aware local geometric guidance. Candidate selection is discrete in the forward pass, while softmax-based gradients are used during training. After each update, a GRU propagates the hidden state \(h^{(\ell)}\) using the selected pair features and predicted displacement. The updated query location is then used to recompute scan candidates and visibility states for the next micro-step. After the final micro-step, the resulting latent state is injected back into the U-Net and propagated through the remaining layers to produce the final transition output.

\paragraph{Latent-trajectory supervision.}
The latent micro-steps are supervised by the corresponding intermediate states of the LiDiff teacher trajectory. Since VCLT operates on sparse query locations rather than the full particle set, we transfer the query displacement back to the source particles to obtain an intermediate predicted cloud $\boldsymbol{\hat{X}^{\ell}}$. This cloud is compared with the corresponding teacher state \(X_{i+\ell}\). We supervise three aspects of the latent evolution: intermediate position agreement, consistency with teacher motion direction, and free-space motion constraints:
$\mathcal{L}_{\mathrm{VCLT}}
=\lambda_{\mathrm{position}}\mathcal{L}_{\mathrm{position}}
+\lambda_{\mathrm{direction}}\mathcal{L}_{\mathrm{direction}}
+\lambda_{\mathrm{freespace}}\mathcal{L}_{\mathrm{freespace}}$.
The VCLT target is teacher-aligned to the corresponding teacher states, rather
than an exact reproduction of the teacher trajectory.
The detailed particle assignment and component definitions are provided in
Appendix~\ref{app:micro-supervision}.

\begin{figure}[tbp]
  \centering
  \setlength{\parskip}{0pt}
  \setlength{\abovecaptionskip}{4pt}
  \setlength{\belowcaptionskip}{0pt}
  \includegraphics[width=\linewidth]{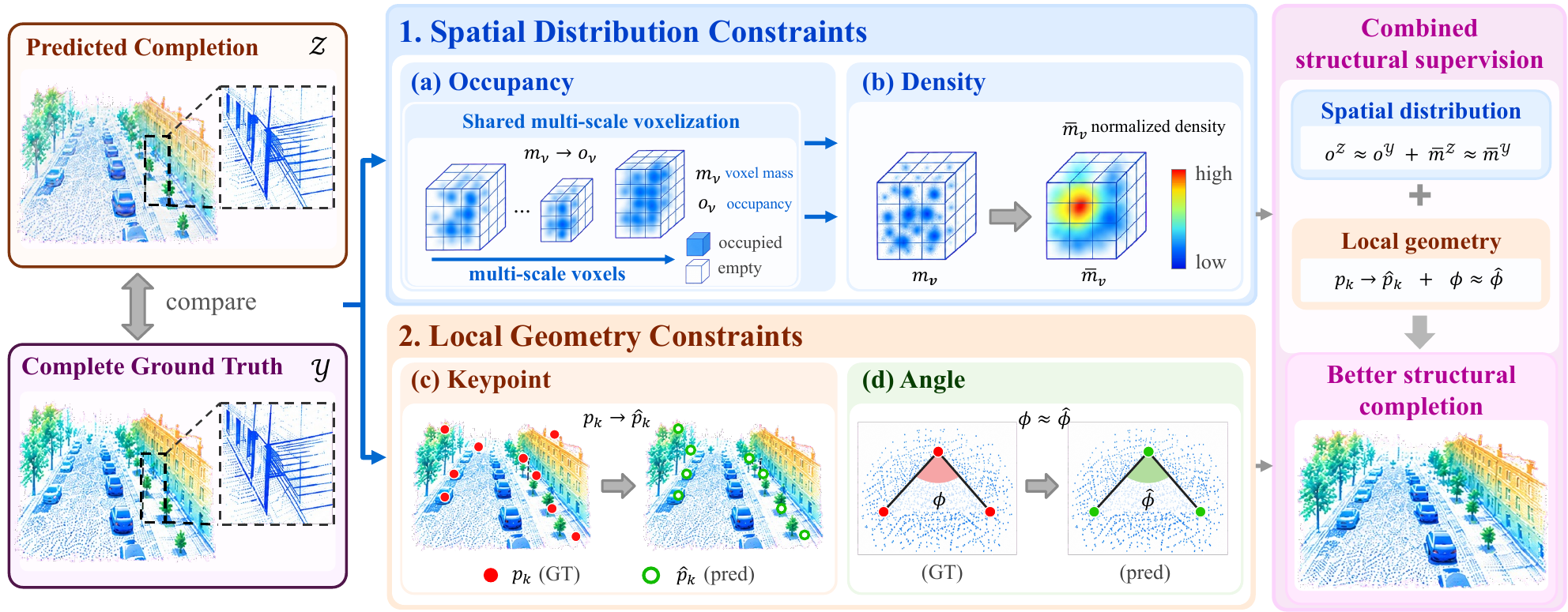}\par
  \nointerlineskip
  \caption{Structural supervision compares the terminal completion $Z$ with
  complete ground truth $Y$. (a,b) Multiscale occupancy and density constraints
  align occupied support and penalize point concentration. (c,d) Saliency-weighted
  keypoint coverage and triplet-angle matching preserve salient locations and
  local corner geometry.}
  \label{fig:structural-supervision}
\end{figure}

\subsection{Structural Supervision and Few-Step Inference}
\label{sec:loss-struc}
Long-transition distillation and latent-trajectory supervision constrain the teacher-aligned trajectory and its endpoint. Here $Z$ denotes the raw terminal student output before optional refinement. We use terminal structural supervision as an auxiliary regularizer for aspects not fully specified by point-level alignment, namely the scene-level spatial distribution and local geometric organization of the final completion.

As illustrated in Figure~\ref{fig:structural-supervision}, this auxiliary objective consists of two complementary groups. The spatial distribution constraints compare the terminal prediction \(Z\) with the complete ground truth \(Y\) through multiscale occupancy and density. Occupancy alignment encourages accurate scene support, while density consistency reduces excessive point concentration in occupied regions. The local geometry constraints preserve salient structures by matching keypoint coverage and local angles, maintaining informative locations and local corner geometry. The structural objective is
$\mathcal{L}_{\mathrm{structure}}
=\lambda_{\mathrm{spatial}}\mathcal{L}_{\mathrm{spatial}}
+\lambda_{\mathrm{local}}\mathcal{L}_{\mathrm{local}}$.

The full training loss combines teacher trajectory supervision, VCLT intermediate supervision, and the auxiliary terminal regularizer:
\begin{equation}
\mathcal{L}
=\lambda_{\mathrm{consistency}}\mathcal{L}_{\mathrm{consistency}}
+\lambda_{\mathrm{VCLT}}\mathcal{L}_{\mathrm{VCLT}}
+\lambda_{\mathrm{structure}}\mathcal{L}_{\mathrm{structure}}.
\label{eq:total-loss}
\end{equation}
Detailed formulations of the structural constraints are provided in Appendix~\ref{app:objective-details}.

At inference time, we tile the partial scan \(P\) to the model point count and add Gaussian noise for initialization. The EMA model is then applied over \(S+1\) evenly spaced teacher times:
\(Z_{n+1}=F_{\bar\theta}(Z_n,t_n,t_{n+1};P)\). Here, \(S\) denotes the number of outer student transitions. Each transition internally executes the teacher-aligned VCLT micro-steps corresponding to the spanned teacher intervals, while the encoder and decoder are evaluated only once. A single LiTE checkpoint therefore supports different inference depths without retraining. For evaluation, the raw output may be passed through the fixed LiDiff refiner to obtain refined results; the refiner is outside student training.

\section{Experiments}
\label{sec:experiments}

\subsection{Experimental Setup}
\label{sec:experimental-setup}

\paragraph{Data and training.}
We train LiTE on only 1,000 scans (5.2\% of the full 19,130-scan
SemanticKITTI training set) for 20 epochs on four H100 80\,GB GPUs. We
evaluate the resulting checkpoint on sequence 08 of SemanticKITTI and
sequence 00 of KITTI-360~\citep{kitti360}. \rev{The student is randomly
initialized, and teacher trajectories are generated offline. Student training
takes 5.8 hours, and trajectory generation about 4.1 GPU-hours.}

\paragraph{Baselines and metrics.}
We compare LMSCNet~\citep{lmscnet}, LODE~\citep{lode}, MID~\citep{mid},
PVD~\citep{pvd}, LiDiff~\citep{lidiff}, LiDPM~\citep{lidpm}, and
ScoreLiDAR~\citep{scorelidar}\rev{, and further compare with
Distillation-DPO~\citep{distillationdpo}, LiFlow~\citep{liflow},
LiNeXt~\citep{linext}, and RapidLiDAR~\citep{rapidlidar} in
Table~\ref{tab:paradigm-comparison}}. We report Chamfer distance (CD), bird's-eye-view
Jensen--Shannon divergence (JSD), EMD using a deterministic 64-point approximation,
and occupancy IoU at 0.5/0.2/0.1\,m, accumulated across frames. Lower CD,
JSD, and EMD and higher IoU indicate better completion.

\paragraph{\rev{Timing protocol.}}
\rev{Latency is measured on one NVIDIA H800 with batch size 1 and GPU
synchronization. We report denoising time and end-to-end time, which adds
input filtering, CPU farthest point sampling, and post-processing
(Appendix~\ref{app:latency}).}

\begin{table}[!t]
\caption{Comparison on SemanticKITTI and KITTI-360.  $\dagger$ marks
refined outputs. \textcolor{bestword}{Pale blue},
\textcolor{secondword}{pale pink}, and \textcolor{thirdword}{cream} cells
indicate the best, second-best, and third-best value in each metric,
respectively. ``--'' denotes an unavailable metric. LiTE uses \textbf{four steps} and
ScoreLiDAR uses \textbf{eight}. }
\label{tab:semantic-kitti-comparison}
\centering
\fontsize{8}{10}\selectfont
\setlength{\tabcolsep}{2.6pt}
\definecolor{rankbest}{RGB}{217,238,240}   %
\definecolor{ranksecond}{RGB}{249,239,247} %
\definecolor{rankthird}{RGB}{252,248,237}  %
\begin{tabular}{lrrrrrrrrrrrr}
\toprule
& \multicolumn{6}{c}{SemanticKITTI} &
\multicolumn{6}{c}{KITTI-360} \\
\cmidrule(lr){2-7}\cmidrule(lr){8-13}
Method & CD$\downarrow$ & JSD$\downarrow$ & EMD$\downarrow$ &
\multicolumn{3}{c}{Voxel IoU$\uparrow$} &
CD$\downarrow$ & JSD$\downarrow$ & EMD$\downarrow$ &
\multicolumn{3}{c}{Voxel IoU$\uparrow$} \\
\cmidrule(lr){5-7}\cmidrule(lr){11-13}
& & & & 0.5 & 0.2 & 0.1 & & & & 0.5 & 0.2 & 0.1 \\
\midrule
LMSCNet~\citep{lmscnet} &
0.641 & 0.431 & -- & 30.80 & 12.10 & 3.70 &
0.979 & 0.496 & -- & 21.58 & 17.28 & 3.03 \\
LODE~\citep{lode} &
1.029 & 0.451 & -- & 33.80 & 16.40 & 5.00 &
1.565 & 0.483 & -- & -- & -- & -- \\
MID~\citep{mid} &
0.503 & 0.470 & -- & 31.60 & 22.70 & 13.10 &
0.637 & 0.476 & -- & 28.15 & 20.20 & \cellcolor{rankthird}11.91 \\
PVD~\citep{pvd} &
1.256 & 0.498 & -- & 15.90 & 4.00 & 0.60 &
-- & -- & -- & -- & -- & -- \\
LiDiff~\citep{lidiff} &
0.434 & 0.444 & \cellcolor{rankthird}22.15 & 31.50 & 16.80 & 4.70 &
0.564 & 0.459 & 21.98 & 29.35 & 16.65 & 4.86 \\
LiDiff\textsuperscript{\ensuremath{\dagger}}~\citep{lidiff} &
0.375 & 0.416 & 23.16 & 32.40 & 23.00 & \cellcolor{rankthird}13.40 &
0.517 & 0.446 & 22.96 & 28.63 & \cellcolor{rankthird}20.47 & \cellcolor{ranksecond}12.53 \\
LiDPM~\citep{lidpm} &
0.446 & 0.440 & 22.64 & 34.10 & 19.50 & 6.30 &
0.472 & 0.448 & 18.34 & 30.97 & 19.05 & 6.71 \\
LiDPM\textsuperscript{\ensuremath{\dagger}}~\citep{lidpm} &
0.377 & 0.403 & 23.47 & \cellcolor{rankthird}36.60 & \cellcolor{ranksecond}25.80 & \cellcolor{rankbest}14.90 &
\cellcolor{ranksecond}0.415 & \cellcolor{rankthird}0.423 & \cellcolor{rankthird}18.24 & \cellcolor{ranksecond}31.53 & \cellcolor{rankbest}22.61 & \cellcolor{rankbest}14.11 \\
ScoreLiDAR~\citep{scorelidar} &
0.406 & 0.425 & 23.14 & 33.65 & 13.11 & 3.26 &
0.472 & 0.444 & 22.80 & 28.14 & 13.45 & 4.08 \\
ScoreLiDAR\textsuperscript{\ensuremath{\dagger}}~\citep{scorelidar} &
\cellcolor{ranksecond}0.342 & \cellcolor{rankthird}0.399 & 23.26 & \cellcolor{rankbest}37.37 & \cellcolor{rankthird}23.45 & 10.76 &
0.452 & 0.437 & 23.02 & 29.07 & 18.10 & 8.94 \\
\midrule
LiTE (ours) &
\cellcolor{rankthird}0.359 & \cellcolor{ranksecond}0.395 & \cellcolor{rankbest}18.71 & 34.82 & 17.19 & 4.93 &
\cellcolor{rankthird}0.447 & \cellcolor{ranksecond}0.407 & \cellcolor{rankbest}17.55 & \cellcolor{rankthird}31.03 & 12.91 & 3.29 \\
LiTE (ours)\textsuperscript{\ensuremath{\dagger}} &
\cellcolor{rankbest}0.283 & \cellcolor{rankbest}0.361 & \cellcolor{ranksecond}18.74 & \cellcolor{ranksecond}36.82 & \cellcolor{rankbest}25.81 & \cellcolor{ranksecond}13.67 &
\cellcolor{rankbest}0.377 & \cellcolor{rankbest}0.388 & \cellcolor{ranksecond}17.69 & \cellcolor{rankbest}31.93 & \cellcolor{ranksecond}20.92 & 9.18 \\
\bottomrule
\end{tabular}
\vspace{-10pt}
\end{table}

\begin{figure}[!b]
  \centering
  \setlength{\parskip}{0pt}
  \setlength{\abovecaptionskip}{4pt}
  \setlength{\belowcaptionskip}{0pt}
  \includegraphics[width=\linewidth]{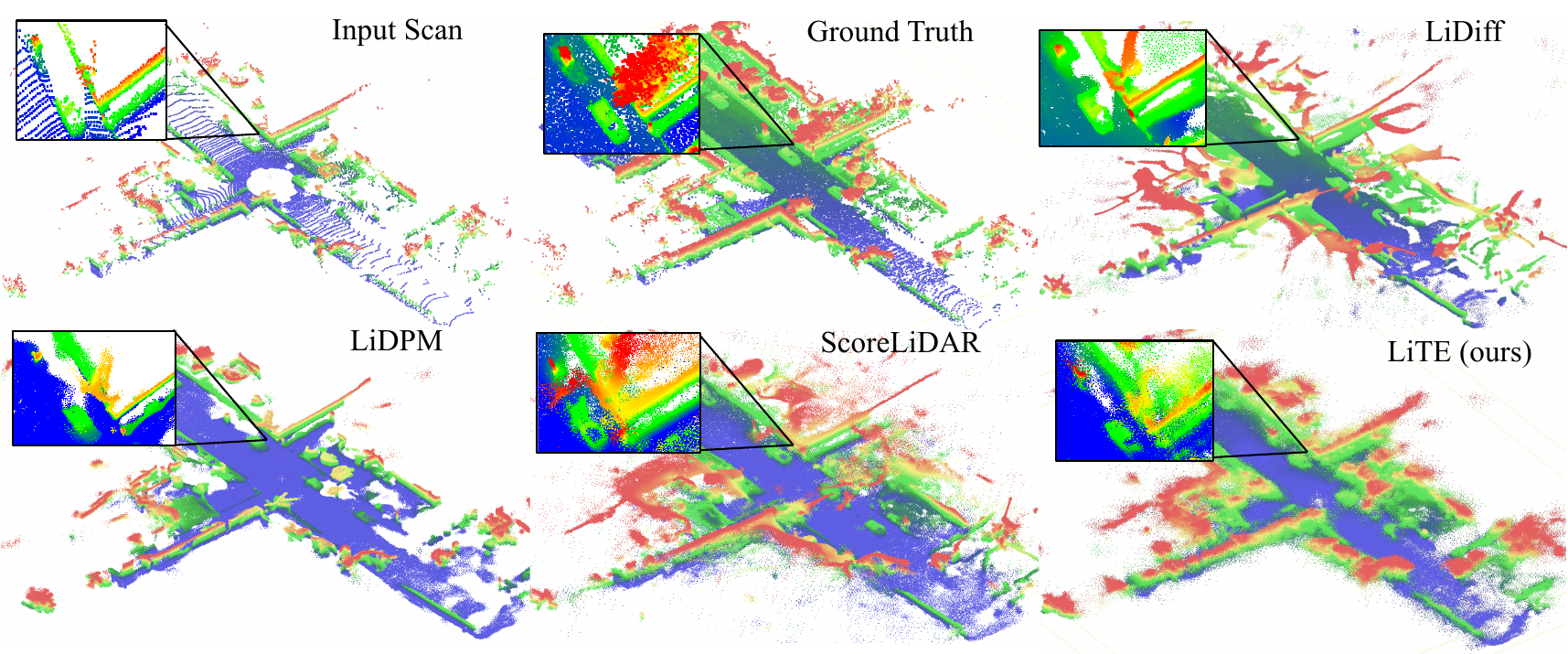}\par
  \nointerlineskip
  \caption{Qualitative completion comparison. Matched insets highlight building-corner
  geometry and surface continuity; the full views show the recovered street layout.}
  \label{fig:comparison-quality}
\end{figure}

\begin{figure}[!t]
  \centering
  \setlength{\parskip}{0pt}
  \setlength{\abovecaptionskip}{4pt}
  \setlength{\belowcaptionskip}{0pt}
  \includegraphics[width=\linewidth]{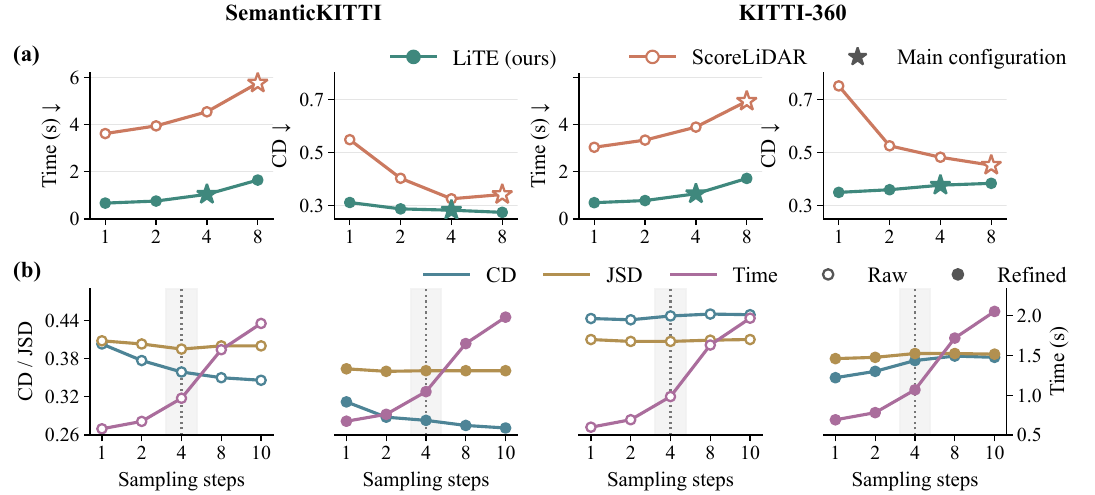}\par
  \nointerlineskip
  \caption{Sampling analysis. (a) Refined latency and CD at matched sampling depths. (b) LiTE sampling sweep; gray bands mark four transitions.}
  \label{fig:matched-depth-tradeoff}
  \label{fig:steps-trends}
\end{figure}

\begin{figure}[!b]
  \centering
  \setlength{\parskip}{0pt}
  \setlength{\abovecaptionskip}{4pt}
  \setlength{\belowcaptionskip}{0pt}
  \includegraphics[width=\linewidth]{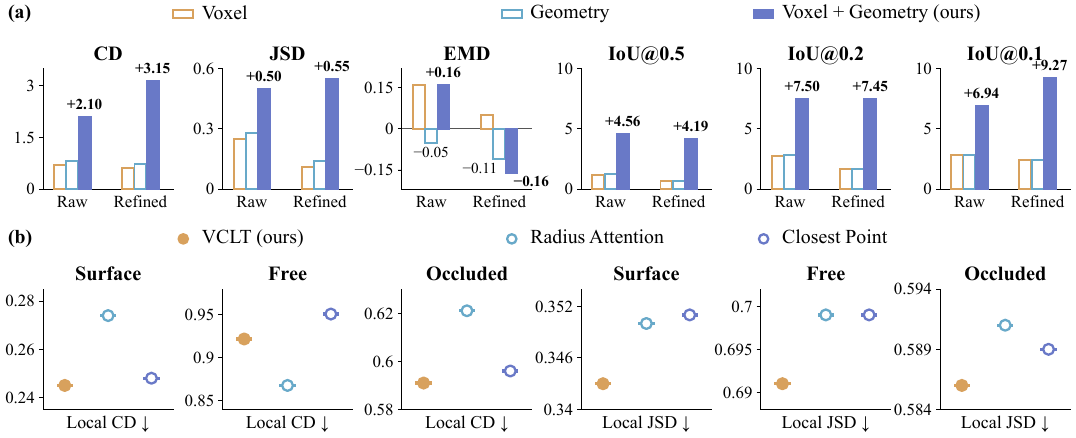}\par
  \nointerlineskip
  \caption{Component analysis. (a) Relative structural-constraint gains over the
  unconstrained trajectory model; full metrics are in Table~\ref{tab:full-structural-ablation}.
  (b) Local errors by source ray class for Table~\ref{tab:router-class-matrix}(b).}
  \label{fig:constraint-contribution}
\end{figure}

\subsection{Overall Results}
\label{sec:overall-results}

\paragraph{Completion quality.}
We use four-transition LiTE as the main configuration in the experiments.
In the comparison (Table~\ref{tab:semantic-kitti-comparison}), LiTE improves
raw CD on SemanticKITTI by 11.6\% over ScoreLiDAR and also improves JSD, EMD,
and IoU at all three voxel sizes, so the gain is not confined to point
proximity but extends to spatial support. Raw CD also falls below the LiDiff
teacher on both datasets, indicating that compressing the trajectory does not
sacrifice accuracy relative to the model it distills. Applying the shared
refiner preserves this ordering, with refined LiTE reducing CD over refined
ScoreLiDAR by 17.3\% on SemanticKITTI and 16.6\% on KITTI-360. The main
exception is fine-scale IoU, where LiDPM remains higher; LiTE instead favors
proximity and mid-scale support. Figure~\ref{fig:comparison-quality}
illustrates the resulting surface recovery beyond scan lines while preserving
the building corner and street layout.

\paragraph{Efficiency performance.}
\rev{Table~\ref{tab:latency-breakdown} decomposes per-frame latency. LiTE
needs 4 full-backbone evaluations, whereas ScoreLiDAR and Distillation-DPO
need 16 because of guidance. LiTE thus reduces denoising time by $2.8\times$
relative to ScoreLiDAR ($2.3\times$ when averaged over frames) and $15\times$
relative to LiDiff; end-to-end, the speedups are $1.4\times$ and $4.5\times$,
as the shared CPU preprocessing dominates. At matched depths, the denoising
speedup grows from $1.3\times$ at two steps to $1.7\times$ at eight, with
lower CD at every depth (Appendix~\ref{app:latency}).}

\begin{table}[!t]
\revon
\caption{Per-frame latency breakdown on SemanticKITTI (seconds), measured on one
NVIDIA H800 with batch size 1. Full-backbone evaluations count both
classifier-free guidance branches. Pre/post-processing comprises label and range
filtering, CPU farthest point sampling, tensor construction, and
post-processing; the shared refiner (0.09\,s) is excluded.}
\label{tab:latency-breakdown}
\centering
\footnotesize
\setlength{\tabcolsep}{3.4pt}
\begin{tabular}{lrcrrrr}
\toprule
Method & Steps & CFG & Backbone evals & Pre/post & Denoising & Total \\
\midrule
LiDiff~\citep{lidiff} & 50 & $w=6.0$ & 100 & 2.97 & 14.74 & 17.71 \\
LiDPM~\citep{lidpm} & 20 & $w=6.0$ & 40 & 5.16 & 7.19 & 12.35 \\
ScoreLiDAR~\citep{scorelidar} & 8 & $w=3.5$ & 16 & 2.97 & 2.70 & 5.67 \\
Distillation-DPO~\citep{distillationdpo} & 8 & $w=3.5$ & 16 & 2.97 & 2.93 & 5.90 \\
\midrule
LiTE (ours) & 4 & none & 4 (+50 VCLT) & 2.97 & \textbf{0.96} & \textbf{3.93} \\
\bottomrule
\end{tabular}
\vspace{-6pt}
\end{table}

\paragraph{\rev{Comparison across paradigms.}}
\rev{Among distillation methods (Table~\ref{tab:paradigm-comparison}), LiTE
achieves the best CD and JSD with a quarter of the full-backbone evaluations.
LiNeXt and RapidLiDAR are non-generative networks that directly optimize the
endpoint, whereas LiTE must also preserve the intermediate evolution of a
generative teacher; they achieve stronger absolute reconstruction. LiFlow, a new flow-matching model with a Chamfer term, reaches
lower CD, while LiTE attains lower JSD and higher fine-scale IoU. Distilling
LiFlow with LiTE yields a four-step student that surpasses its teacher on all
refined metrics while cutting latency from 2.83\,s to 0.97\,s.}

\begin{table}[!t]
\revon
\caption{Comparison across completion paradigms on SemanticKITTI sequence 08.
$\dagger$ marks refined outputs. CD and BEV-JSD of the baselines are as
reported in the respective papers; unreported IoU values are evaluated by us.
Full-backbone evaluations include both guidance branches and exclude
refinement. Published results may differ in evaluation frames and ground-truth
sampling, so this table is a reference rather than a strictly matched
comparison. The bottom row distills the LiFlow teacher with LiTE.}
\label{tab:paradigm-comparison}
\centering
\footnotesize
\setlength{\tabcolsep}{2.6pt}
\resizebox{\linewidth}{!}{%
\begin{tabular}{llrrrrrrrr}
\toprule
Method & Paradigm & Evals & CD$\downarrow$ & CD$^\dagger\downarrow$ & JSD$\downarrow$ & JSD$^\dagger\downarrow$ &
\multicolumn{3}{c}{IoU$^\dagger\uparrow$} \\
\cmidrule(lr){8-10}
& & & & & & & 0.5 & 0.2 & 0.1 \\
\midrule
ScoreLiDAR~\citep{scorelidar} & distillation & 16 & 0.406 & 0.342 & 0.425 & 0.399 & 37.37 & 23.45 & 10.76 \\
Distillation-DPO~\citep{distillationdpo} & distillation & 16 & 0.414 & 0.354 & 0.419 & 0.387 & 36.35 & 24.13 & 11.83 \\
LiTE (ours, LiDiff teacher) & distillation & 4 & \textbf{0.359} & \textbf{0.283} & \textbf{0.395} & \textbf{0.361} & 36.82 & 25.81 & 13.67 \\
\midrule
LiFlow~\citep{liflow} & flow matching & 18 & 0.309 & 0.228 & 0.416 & 0.367 & 37.2 & 25.1 & 12.9 \\
LiTE (ours, LiFlow teacher) & distillation & 4 & \textbf{0.297} & \textbf{0.213} & \textbf{0.388} & \textbf{0.359} & \textbf{38.13} & \textbf{26.01} & \textbf{13.63} \\
\midrule
LiNeXt~\citep{linext} & direct reconstruction & 1 & 0.214 & 0.149 & 0.336 & 0.331 & 41.97 & 31.25 & 15.09 \\
RapidLiDAR~\citep{rapidlidar} & direct reconstruction & 1 & 0.206 & 0.138 & 0.332 & 0.330 & 41.82 & 31.10 & 15.86 \\
\bottomrule
\end{tabular}}
\vspace{-6pt}
\end{table}

\subsection{Ablation Study}
\label{sec:ablation}

\paragraph{Structural supervision.}
Table~\ref{tab:big-ablation} highlights the role of the transition formulation.
Without terminal structural constraints, trajectory consistency already reaches
0.292 refined CD, already better than the direct path with both Voxel and
Geometry constraints (0.385). With the same constraints, it further improves
to 0.283, showing that the transition formulation contributes beyond terminal
structural supervision. The direct path uses the $X+\Delta_\theta$ endpoint
parameterization and does not include EMA endpoint agreement\rev{, but retains
VCLT and its micro-step supervision. Single-factor controls in
Appendix~\ref{app:isolation-ablation} show that the parameterization accounts
for most of this gap, while EMA agreement adds a smaller gain}. Figure~\ref{fig:constraint-contribution}(a) then isolates the
terminal structural constraints within trajectory consistency: voxel and
geometry supervision provide complementary support and local-structure gains,
with their combination giving the strongest result. Full results are in
Appendix~\ref{app:structural-ablation}.

\begin{table}[!t]
\caption{Core transition-formulation ablations on SemanticKITTI at four
steps. $\dagger$ denotes refined outputs. \textcolor{bestword}{Pale blue},
\textcolor{secondword}{pale pink}, and \textcolor{thirdword}{cream} mark best,
second-best, and third-best values.}
\label{tab:big-ablation}
\centering
\fontsize{8}{9}\selectfont
\setlength{\tabcolsep}{3.0pt}
\renewcommand{\arraystretch}{1.0}
\definecolor{rankbest}{RGB}{217,238,240}
\definecolor{ranksecond}{RGB}{249,239,247}
\definecolor{rankthird}{RGB}{252,248,237}
\begin{tabular}{llrrrrr}
\toprule
Form. & Terminal & CD$\downarrow$ & CD$^\dagger\downarrow$ & IoU$^\dagger_{0.5}\uparrow$ & IoU$^\dagger_{0.2}\uparrow$ & IoU$^\dagger_{0.1}\uparrow$ \\
\midrule
Direct path & None & 0.524 & 0.473 & 27.36 & 15.72 & 7.94 \\
Direct path & Voxel + Geometry & \cellcolor{rankthird}0.434 & \cellcolor{rankthird}0.385 & \cellcolor{rankthird}28.08 & \cellcolor{rankthird}16.21 & \cellcolor{rankthird}8.31 \\
Trajectory consistency & None & \cellcolor{ranksecond}0.367 & \cellcolor{ranksecond}0.292 & \cellcolor{ranksecond}35.34 & \cellcolor{ranksecond}24.02 & \cellcolor{ranksecond}12.51 \\
Trajectory consistency & Voxel + Geometry & \cellcolor{rankbest}0.359 & \cellcolor{rankbest}0.283 & \cellcolor{rankbest}36.82 & \cellcolor{rankbest}25.81 & \cellcolor{rankbest}13.67 \\
\bottomrule
\end{tabular}
\vspace{-8pt}
\end{table}

\paragraph{\rev{Isolating teacher-aligned evolution.}}
\rev{Single-factor controls (Appendix~\ref{app:isolation-ablation}) show that
removing the intermediate teacher-state supervision, with architecture,
parameters, and compute fixed, raises refined CD from 0.283 to 0.473, identifying
teacher-aligned supervision as the main source of the gain. Every VCLT component moves
the results outside the seed range (0.279--0.283), most of all GRU history and
free-space supervision, and a minimal supervision configuration is clearly
worse (0.343).}

\paragraph{Matching mechanism.}
The gain could come from a stronger matcher rather than visibility
conditioning, so we compare VCLT with Closest Point and Radius Attention.
Either replacement worsens refined CD and cuts 0.1\,m IoU by more than two
points (Table~\ref{tab:matching-ablation}a). Breaking the error down by source
ray class (Table~\ref{tab:router-class-matrix}b), VCLT attains the lowest
local CD on surfaces and occluded regions and the lowest JSD in all classes,
whereas Radius Attention is better only in free space
(Figure~\ref{fig:constraint-contribution}b). The regional gains therefore match
visibility-dependent conditioning rather than a uniformly stronger matcher.
\rev{Single-component removals are reported above.}

\paragraph{Sampling depth and refinement.}
The sampling sweep in Figure~\ref{fig:steps-trends}(b) sets the main
configuration. Raw SemanticKITTI CD improves up to four transitions and then
saturates: extending to ten nearly doubles \rev{denoising time} for only another 3.6\%
reduction. We therefore adopt four transitions. Refinement improves both point
proximity and fine-scale occupancy, while its effect on EMD is comparatively
small. It therefore complements, rather than merely duplicates, the effect of
increasing the number of student transitions.
Complete per-step measurements are in Appendix~\ref{app:sampling-results}.

\begin{table}[!h]
\caption{Matching ablations on SemanticKITTI at four steps. (a) Full-scene
metrics; $\dagger$ denotes refinement. (b) Source-class local diagnostics.}
\label{tab:matching-ablation}
\label{tab:router-class-matrix}
\centering
\definecolor{rankbest}{RGB}{217,238,240}
\definecolor{ranksecond}{RGB}{249,239,247}
\definecolor{rankthird}{RGB}{252,248,237}
\fontsize{8}{9}\selectfont
\renewcommand{\arraystretch}{1.0}
\begin{tabular}{@{}c@{\hspace{10pt}}c@{}}
\setlength{\tabcolsep}{2.0pt}%
\renewcommand{\arraystretch}{1.183}%
\begin{tabular}[t]{lrrrrrr}
\toprule
Matching Type & CD$\downarrow$ & JSD$\downarrow$ & EMD$\downarrow$ &
\multicolumn{3}{c}{Voxel IoU$\uparrow$} \\
\cmidrule(lr){5-7}
& & & & 0.5 & 0.2 & 0.1 \\
\midrule
VCLT & 0.359 & \cellcolor{rankthird}0.395 & \cellcolor{rankbest}18.71 & \cellcolor{rankthird}34.82 & 17.19 & 4.93 \\
VCLT$^{\dagger}$ & \cellcolor{rankbest}0.283 & \cellcolor{rankbest}0.361 & \cellcolor{ranksecond}18.74 & \cellcolor{rankbest}36.82 & \cellcolor{rankbest}25.81 & \cellcolor{rankbest}13.67 \\
\midrule
Radius Attention & 0.374 & \cellcolor{rankthird}0.395 & \cellcolor{rankthird}18.75 & 33.63 & 14.73 & 3.93 \\
Radius Attention$^{\dagger}$ & \cellcolor{ranksecond}0.295 & \cellcolor{ranksecond}0.363 & \cellcolor{rankthird}18.75 & \cellcolor{ranksecond}35.60 & \cellcolor{ranksecond}22.89 & \cellcolor{rankthird}10.81 \\
\midrule
Closest Point & 0.376 & 0.401 & \cellcolor{rankbest}18.71 & 32.49 & 16.21 & 5.18 \\
Closest Point$^{\dagger}$ & \cellcolor{rankthird}0.311 & \cellcolor{ranksecond}0.363 & \cellcolor{rankbest}18.71 & 34.43 & \cellcolor{rankthird}22.17 & \cellcolor{ranksecond}11.28 \\
\bottomrule
\end{tabular} &
\setlength{\tabcolsep}{1.6pt}%
\begin{tabular}[t]{llcc}
\toprule
Source Class & Matching Type & Local CD$\downarrow$ & Local JSD$\downarrow$ \\
\midrule
\multirow{3}{*}{Surface}
& VCLT & \cellcolor{rankbest}0.245 & \cellcolor{rankbest}0.343 \\
& Radius Attention & 0.274 & \cellcolor{ranksecond}0.350 \\
& Closest Point & \cellcolor{ranksecond}0.248 & 0.351 \\
\midrule
\multirow{3}{*}{Free}
& VCLT & \cellcolor{ranksecond}0.922 & \cellcolor{rankbest}0.691 \\
& Radius Attention & \cellcolor{rankbest}0.868 & \cellcolor{ranksecond}0.699 \\
& Closest Point & 0.951 & \cellcolor{ranksecond}0.699 \\
\midrule
\multirow{3}{*}{Occluded}
& VCLT & \cellcolor{rankbest}0.591 & \cellcolor{rankbest}0.586 \\
& Radius Attention & 0.621 & 0.591 \\
& Closest Point & \cellcolor{ranksecond}0.596 & \cellcolor{ranksecond}0.589 \\
\bottomrule
\end{tabular} \\
\noalign{\vskip 6pt}
\textbf{(a) Overall matching-type ablation} &
\textbf{(b) Source-class matching analysis}
\end{tabular}
\vspace{-10pt}
\end{table}

\section{Conclusion}

Fast LiDAR scene completion requires preserving the geometric evolution of
iterative generation without paying for a full backbone evaluation at every
step. LiTE addresses this by executing each long student transition as an
internal segment of the teacher trajectory: the backbone establishes the
transition once, while a latent state carries its intermediate evolution and
keeps local conditioning aligned as it moves.

Across SemanticKITTI and KITTI-360, LiTE delivers lower reconstruction error
and substantially lower latency than \rev{prior few-step distillation methods
and its diffusion teacher, and the same framework improves upon a stronger
flow-matching teacher}. These
results show that teacher-aligned internal evolution retains information that
endpoint-only supervision loses, while allowing one model to operate at
multiple inference depths. LiTE thus turns the trajectory structure of
iterative completion into practical inference efficiency. \rev{As a limitation, CPU input
preprocessing now dominates LiTE's end-to-end latency.}

\subsection*{AI use statement}
In this work, we used generative AI tools to assist with manuscript editing and
formatting, reference formatting and verification, and literature search. We
have not used generative AI tools to develop the method, design or run the
experiments, or produce the results, and these tasks are not applicable to this
work. We have reviewed all AI-assisted work and verified every reference
against its official record. We take responsibility for the final content of
this work, including text, claims, and artifacts produced with the aid of
generative AI.

\subsection*{Ethics statement}
This work studies LiDAR scene completion on the public SemanticKITTI and
KITTI-360 driving datasets. It does not involve human subjects, personal data,
or models that act in the physical world, and we do not foresee ethical
concerns beyond those already associated with autonomous-driving perception
research.

\subsection*{Reproducibility statement}
We specify the training budget and evaluation protocol in
Section~\ref{sec:experimental-setup}. The training objectives are defined in
Sections~\ref{sec:loss-consistency}--\ref{sec:loss-struc} and detailed in
Appendices~\ref{app:objective-details}--\ref{app:micro-supervision}, the
compared matching alternatives are specified in
Appendix~\ref{app:matching-baselines}, and the complete sampling and structural
measurements are reported in
Appendices~\ref{app:sampling-results}--\ref{app:structural-ablation}\rev{,
with the latency protocol, recent-method comparisons, and isolation ablations
in Appendices~\ref{app:latency}--\ref{app:isolation-ablation}}.

\section*{References}

\bibliography{iclr2027_conference}
\bibliographystyle{iclr2027_conference}

\clearpage
\appendix
\renewcommand{\topfraction}{0.9}
\renewcommand{\bottomfraction}{0.8}
\renewcommand{\textfraction}{0.08}
\renewcommand{\floatpagefraction}{0.85}
\setcounter{topnumber}{3}
\setcounter{totalnumber}{4}
\raggedbottom
\section*{Appendix overview}
This appendix provides supplementary material in \rev{nine} groups.
\begin{itemize}
  \item \textbf{Extended related work.} Appendix~\ref{app:related-work}
  reviews related literature in more depth.
  \item \textbf{Training details.} Appendix~\ref{app:training-details}
  lists the training configuration used for the main LiTE model.
  \item \textbf{Method and objective details.} Appendix~\ref{app:objective-details}
  gives the full endpoint and structural objectives, and
  Appendix~\ref{app:micro-supervision} the intermediate path supervision.
  \item \textbf{Complete experimental results.} Appendix~\ref{app:sampling-results}
  reports all sampling and refinement measurements, and
  Appendix~\ref{app:structural-ablation} the full structural ablations,
  including the direct-path comparison.
  \item \textbf{Baseline definitions.} Appendix~\ref{app:matching-baselines}
  defines the matching alternatives used in the ablation study.
  \item \rev{\textbf{Latency protocol.} Appendix~\ref{app:latency} details the
  timing protocol, matched-depth latency, and deployment considerations.}
  \item \rev{\textbf{Recent methods.} Appendix~\ref{app:recent-methods}
  compares LiTE with recent completion paradigms and reports the configurations
  of the distillation baselines.}
  \item \rev{\textbf{Isolation ablations.} Appendix~\ref{app:isolation-ablation}
  reports single-factor controls for the core mechanisms.}
  \item \textbf{More visual results.} Appendix~\ref{app:more-visuals}
  shows additional qualitative completion examples.
\end{itemize}

\section{More Related Works}
\label{app:related-work}

\paragraph{Scene and point-cloud completion.}
Semantic scene completion predicts the occupied and semantic structure of a
scene from partial observations. SSCNet established the task by jointly
predicting occupancy and semantics from a single depth image~\citep{sscnet},
and SemanticKITTI and KITTI-360 extended evaluation to outdoor LiDAR
sequences~\citep{semantickitti,kitti360}. Early LiDAR methods represent the
scene as a voxel grid and apply multiscale or sparse convolutions: LMSCNet
performs lightweight multiscale completion~\citep{lmscnet}, S3CNet operates
directly on sparse point clouds~\citep{s3cnet}, and SCPNet couples completion
with segmentation and uses multiple input sweeps~\citep{scpnet}; a related
line uses completion as a shape prior for segmentation~\citep{js3cnet}.
Because the grid is memory-bound, later work replaces explicit voxels with
continuous fields, including self-supervised signed-distance fields~\citep{mid},
locally implicit eikonal surfaces~\citep{lode}, and compact discrete
representations~\citep{ultralidar}. At the object level, PCN introduced a
learned point decoder~\citep{pcn}, CRN refines coarse predictions across
scales~\citep{crn}, and SnowflakeNet generates points through snowflake
deconvolution~\citep{snowflakenet}; PMP-Net learns multi-step point moving
paths~\citep{pmpnet}, PoinTr casts completion as a set-to-set transformer
problem~\citep{pointr}, AnchorFormer learns discriminative anchor
nodes~\citep{anchorformer}, ProxyFormer aligns proxy features for the missing
part~\citep{proxyformer}, and LAKe-Net localizes aligned keypoints to preserve
topology~\citep{lakenet}. These methods show that generating points through a
sequence of displacements is more powerful than a single regression, which
motivates our trajectory view. They are, however, either bound to a grid or
optimization pipeline, or object-centric, and none of them addresses the cost
of iteratively re-evaluating the generative model or the reliability of scan
conditioning at scene scale.

\paragraph{Diffusion-based geometry and conditioning.}
Diffusion models provide the generative backbone of our method. Point
diffusion generates shapes by denoising point
sets~\citep{diffusionpointcloud}, point--voxel diffusion combines explicit
points with a voxel backbone~\citep{pvd}, LION operates in a latent
space~\citep{lion}, and PointInfinity makes point diffusion
resolution-invariant~\citep{pointinfinity}; SuperPC and PCDreamer extend point
diffusion to restoration, upsampling, and conditional completion with image
priors~\citep{superpc,pcdreamer}. For outdoor scenes, LiDiff applies DDPMs
directly to scene-scale point clouds~\citep{lidiff} and LiDPM reformulates the
noise schedule for point-level diffusion~\citep{lidpm}. Beyond geometry,
diffusion-based reconstruction also serves as a learning signal for balanced
visual representations~\citep{dcr,aucgr}, and diffusion bridge models learn
direct transports between paired distributions~\citep{gooddiffusion}. These models produce
detailed geometry but recover a scene through many denoising steps.
Conditioning them on the observed scan requires aggregating local evidence:
PointNet++ provides hierarchical set abstraction~\citep{pointnet2} and the
Point Transformer introduces local attention~\citep{pointtransformer}, while
DGCNN builds dynamically updated neighborhood graphs~\citep{dgcnn}; ray-based
occupancy mapping further separates measured surfaces, free space, and unknown
regions~\citep{octomap}. We combine these ideas: VCLT re-matches queries as
they move and routes local versus global motion according to sensor-ray
visibility, which fixed nearest-neighbor conditioning cannot do.

\paragraph{Efficient sampling and distillation.}
DDPMs and score-based models connect generation to iterative denoising and
probability-flow integration~\citep{ddpm,scoresde}. One route to acceleration
uses better numerical solvers: DDIM takes deterministic implicit
steps~\citep{ddim}, PNDM and DPM-Solver raise the solver
order~\citep{pndm,dpmsolver}, and UniPC unifies predictor--corrector
sampling~\citep{unipc}; another redesigns the noise schedule and
preconditioning~\citep{edm}. These methods reduce the number of evaluations
but still evaluate the full denoiser at every retained step, so their cost
grows with the number of steps. Distillation instead moves the acceleration
cost into training. Progressive distillation halves the number of steps by
matching a 2-step teacher update~\citep{progressivedistillation};
consistency models learn a direct mapping from any noise level to the
endpoint~\citep{consistencymodels,improvedconsistency}; and CTM generalizes
consistency to arbitrary trajectory intervals~\citep{ctm}. Distribution
matching and plug-and-play distillation accelerate image generators through
distributional or adversarial objectives~\citep{dmd,plugplaydistill}, and flow
matching and rectification construct near-straight probability paths for
1-step generation~\citep{flowmatching,instaflow}. Efficiency is pursued in other generative
settings as well, for example by debiasing text-to-image diffusion through a
lightweight text-encoder update with virtually no extra sampling
cost~\citep{lightfair} and by designing efficient draft topologies for
speculative Jacobi decoding in autoregressive image
generation~\citep{shapespeculation}. For LiDAR completion,
ScoreLiDAR distills LiDiff into an 8-step student and adds structural
supervision~\citep{scorelidar}\rev{, and Distillation-DPO further aligns the
distilled student with preference pairs~\citep{distillationdpo}}. These methods shorten the path but still
propagate each transition through the entire student network. Building on CTM's arbitrary-interval transition parameterization, LiTE focuses on
internal execution: teacher-aligned latent states evolve inside one student
evaluation, moving queries refresh visibility-dependent conditioning, and
terminal structural supervision constrains the final output.

\paragraph{\rev{Recent completion paradigms.}}
\rev{Several recent methods train new completion models rather than
accelerating a given generator. LiFlow replaces diffusion with conditional
flow matching and adds a Chamfer matching term~\citep{liflow}. LiNeXt and
RapidLiDAR are non-generative networks that predict the completed scene in a
single forward pass, with dedicated refinement networks~\citep{linext,rapidlidar}.
These methods are complementary to LiTE, which
distills a given generative teacher; Appendix~\ref{app:recent-methods}
compares them quantitatively and shows that LiTE can use LiFlow as its
teacher.}

\section{Training Details}
\label{app:training-details}

We use the same configuration for the main SemanticKITTI experiments and the
matching ablations unless an ablation explicitly changes the model variant.
Table~\ref{tab:training-details} records the settings that affect training;
evaluation-only settings and filesystem paths are omitted. The values are
taken from the resolved configuration of the official runs.

\begin{table}[!t]
  \centering
  \caption{Training configuration for LiTE.}
  \label{tab:training-details}
  \setlength{\tabcolsep}{4pt}
  \renewcommand{\arraystretch}{1.08}
  \begin{tabular}{@{}p{0.25\linewidth}p{0.68\linewidth}@{}}
    \toprule
    \textbf{Group} & \textbf{Setting} \\
    \midrule
    Data & SemanticKITTI sequences 00--07, 09, 10 for training and sequence 08 for validation; 100 training frames and 20 validation frames per sequence. \\
    Representation & Voxel resolution $0.05\,\mathrm{m}$; 180{,}000 points per scan; range clipped to $50\,\mathrm{m}$. \\
    Teacher & LiDiff teacher with 50 denoising steps and the linear schedule used by LiDiff ($\beta_\mathrm{start}=3.5\times10^{-5}$, $\beta_\mathrm{end}=0.007$). \\
    Sampling & EMA-anchor training; $\Delta t_{\max}=50$ with weighted interval-span sampling; uniformly sampled start time; EMA-anchor probability 0.8. \\
    Student & Recurrent trajectory-consistency transition with $d_{\mathrm{out}}=96$; four attention heads of dimension 128 at stage $x4$; 8 coarse and 4 fine candidates; EMA target rate 0.99. \\
    Objective & $\mathcal{L}_{\mathrm{consistency}}$ with $\mathcal{S}_{\boldsymbol\lambda}$ point-set terms and Huber $\beta=0.1$; $\mathcal{L}_{\mathrm{VCLT}}$ combines position, direction, and free-space supervision with weight 0.5. \\
    Structural terms & Voxel sizes $(0.1,0.2)\,\mathrm{m}$ with weights $(0.7,0.3)$; precision, recall, and detail weights $(1.0,0.05,1.0)$. \\
    Optimizer & Adam-style training with learning rate $10^{-4}$, zero weight decay, gradient clipping at 10, and a half-cosine schedule starting after 40\% of training. \\
    Runtime & Four H100 80\,GB GPUs; batch size 2 per process; two data-loader workers per process; 32-bit precision; 20 epochs; random seed 42. \\
    \rev{Initialization} & \rev{Random initialization; the LiDiff teacher is used only offline to generate trajectories.} \\
    Selection & Validation every epoch; checkpoints ranked by validation detail score, with the best five retained. \\
    \bottomrule
  \end{tabular}
\end{table}

The four-transition model used in the main comparisons is obtained by applying
the same trained transition operator four times at inference. The ablation
models retain the data, sampler, optimizer, and loss settings above and change
only the component under study.

\section{Detailed Endpoint and Structural Objectives}
\label{app:objective-details}

\subsection{Direct teacher supervision}
The EMA endpoint target changes as training proceeds and can lag the online
model, so we anchor each transition to the recorded teacher state as well. For
point $n$, let
$\widehat d_n=\widehat x_{j,n}-x_{i,n}$ and
$d_n^{\mathrm{T}}=x_{j,n}-x_{i,n}$ denote the predicted and teacher
displacements.  We define
$\mathcal{M}=\{n:\lVert d_n^{\mathrm{T}}\rVert_2>\epsilon\}$ and
$\boldsymbol\lambda^{\mathrm{T}}=(\lambda_{\mathrm{ta}},
\lambda_{\mathrm{tp}},\lambda_{\mathrm{tc}})$.  The direct teacher loss is
\begin{align}
\mathcal{L}_{\mathrm{teacher}}={}&
\mathcal{S}_{\boldsymbol\lambda^{\mathrm{T}}}
(\widehat X_j,X_j) \notag\\
&+\frac{\lambda_{\mathrm{td}}}{|\mathcal{M}|}
\sum_{n\in\mathcal{M}}
\left[1-\operatorname{cos}(\widehat d_n,d_n^{\mathrm{T}})\right] \notag\\
&+\frac{\lambda_{\mathrm{tm}}}{|\mathcal{M}|}
\sum_{n\in\mathcal{M}}\ell_{\mathrm{H}}
\left(\log(1+\lVert\widehat d_n\rVert_2),
\log(1+\lVert d_n^{\mathrm{T}}\rVert_2)\right).
\label{eq:teacher-state}
\end{align}

\subsection{Structural supervision}
Matching point positions constrains proximity but not where points are
distributed or whether local shape is preserved. The structural terms therefore
compare the terminal prediction $Z$ with the complete ground truth $Y$ at two
levels, and the following components constitute the structural objective.
\paragraph{Multiscale occupancy and density.}
Point level matching does not prevent many predicted points from concentrating
in the same region.  We therefore compare how $Z$ and $Y$ occupy space.  To
retain coordinate gradients, each point distributes trilinear mass $m_v$ to
its eight neighboring voxels, which is converted to a saturating occupancy
$o_v=1-\exp(-m_v)$.  For voxel sizes $h\in\{0.1,0.2\}\,$m, we use
\begin{equation}
\mathcal{L}_{\mathrm{occupancy}}^{h}
=1-\frac{2\langle o^Z,o^Y\rangle+\epsilon}
{\lVert o^Z\rVert_2^2+\lVert o^Y\rVert_2^2+\epsilon},\qquad
\mathcal{L}_{\mathrm{density}}^{h}
=\ell_{\mathrm{H}}\bigl(\log(1+\bar m^Z),\log(1+\bar m^Y)\bigr)
\label{eq:voxel-loss}
\end{equation}
where $\bar m$ denotes mass normalized by the mean positive mass at that scale.
The Dice term aligns fine and coarse occupied support.  Because occupancy
saturates once a voxel is filled, it cannot detect duplicate points inside that
voxel.  The normalized density term restores this information and penalizes
many to one point collisions.

\paragraph{Salient geometry preservation.}
Voxel occupancy records where points are present, but not whether a local
corner retains its shape.  We therefore extract 512 GT keypoints using
dual scale ISS/PCA saliency.  The ratio of the smallest to largest neighborhood
covariance eigenvalue is high where geometry varies along all three axes and
therefore favors corner structures.  For keypoint $p_k$ with saliency $s_k$, let
$\widehat p_k=\operatorname{NN}_Z(p_k)$ be its predicted representative.  We
cover the salient structures and preserve the angles of selected local and
structural triplets through
\begin{equation}
\mathcal{L}_{\mathrm{keypoint}}
=\frac{\sum_k s_k\ell_{\mathrm{H}}(\widehat p_k,p_k)}
{\sum_k s_k+\epsilon},\qquad
\mathcal{L}_{\mathrm{angle}}
=\ell_{\mathrm{H}}(\cos\widehat\phi,\cos\phi).
\label{eq:geometry-loss}
\end{equation}
Here, $\phi$ is the GT angle of a keypoint triplet and $\widehat\phi$ is the
angle formed by their predicted representatives.  Keypoint coverage retains
informative locations, while angle matching prevents corners from being
flattened without requiring dense geometric labels.

\section{Detailed Intermediate Path Supervision}
\label{app:micro-supervision}

The recurrent matcher operates on sparse query locations, whereas the teacher
trajectory retains the identities of all particles.  Let $q_m^{(\ell)}$ be
query $m$ after micro step $\ell$, and let $x_{i,n}$ be source particle $n$.
We assign each source particle to its nearest initial query,
\begin{equation}
\pi(n)=\arg\min_m\lVert x_{i,n}-q_m^{(0)}\rVert_2,
\qquad
\widehat x_n^{(\ell)}=x_{i,n}+
q_{\pi(n)}^{(\ell)}-q_{\pi(n)}^{(0)}.
\label{eq:appendix-path-lifting}
\end{equation}
This transfer produces a full predicted cloud $\widehat X^{(\ell)}$ at every
micro step.  Its target is the LiDiff state $X_{i+\ell}$ at the same teacher
interval.  We average their smooth $L_1$ distance along the path,
\begin{equation}
\mathcal{L}_{\mathrm{position}}
=\frac{1}{L}\sum_{\ell=1}^{L}
\ell_{\mathrm{H}}\bigl(\widehat X^{(\ell)},X_{i+\ell}\bigr).
\label{eq:appendix-micro-position}
\end{equation}

Position matching alone does not specify how particles move between adjacent
states.  Define the predicted and teacher interval displacements as
\begin{equation}
\Delta\widehat x_n^{(\ell)}=\widehat x_n^{(\ell)}-
\widehat x_n^{(\ell-1)},\qquad
\Delta x_n^{\mathrm{T},(\ell)}=x_{i+\ell,n}-x_{i+\ell-1,n}.
\label{eq:appendix-micro-displacements}
\end{equation}
Let $\mathcal{M}_\ell$ contain particles whose teacher displacement is larger
than a small threshold.  Their direction loss is
\begin{equation}
\mathcal{L}_{\mathrm{direction}}
=\frac{1}{\sum_{\ell}|\mathcal{M}_\ell|}
\sum_{\ell=1}^{L}\sum_{n\in\mathcal{M}_\ell}
\left[1-\operatorname{cos}\bigl(
\Delta\widehat x_n^{(\ell)},\Delta x_n^{\mathrm{T},(\ell)}\bigr)\right].
\label{eq:appendix-micro-direction}
\end{equation}

Finally, a point routed to free space should not move toward the sensor.  Let
$w_{n,\mathrm{free}}^{(\ell)}$ be its lifted free space weight and
$e_n^{(\ell-1)}=\widehat x_n^{(\ell-1)}/
\lVert\widehat x_n^{(\ell-1)}\rVert_2$ its outward radial direction.  We use
\begin{equation}
\mathcal{L}_{\mathrm{freespace}}
=\frac{\sum_{\ell,n}w_{n,\mathrm{free}}^{(\ell)}
\left[-\Delta\widehat x_n^{(\ell)\top}e_n^{(\ell-1)}\right]_+}
{\sum_{\ell,n}w_{n,\mathrm{free}}^{(\ell)}+\epsilon}.
\label{eq:appendix-micro-free}
\end{equation}
Equations~\ref{eq:appendix-micro-position},
\ref{eq:appendix-micro-direction}, and \ref{eq:appendix-micro-free} provide
the detailed terms used to instantiate the VCLT objective in the main text.

\section{Complete Sampling and Refinement Results}
\label{app:sampling-results}

This appendix reports the complete sampling and refinement measurements that
support the main text, keeping raw and refined outputs separate. \rev{Unless
stated otherwise, inference times follow the timing protocol of
Section~\ref{sec:experimental-setup}: one NVIDIA H800 per frame, batch size 1,
and end-to-end time including input preprocessing (Appendix~\ref{app:latency}).}

\subsection{Matched comparison with ScoreLiDAR}
ScoreLiDAR is the closest distillation-based competitor, so we compare the two
over a range of matched sampling depths rather than at a single operating
point. As Figure~\ref{fig:matched-depth-tradeoff}(a) shows, LiTE has lower
CD at every matched depth on both datasets. \rev{With the same preprocessing
on both sides, four-step LiTE on SemanticKITTI reaches refined CD 0.283 in
4.02\,s end-to-end, compared with 0.326 in 4.54\,s for four-step ScoreLiDAR;
the eight-step comparison is 0.275 versus 0.342 at 4.62 versus 5.76\,s. At
a single step the end-to-end times are on par (3.64 versus 3.62\,s), because
the VCLT micro-steps add a roughly fixed cost.} ScoreLiDAR's CD worsens when
moving from four to eight steps on SemanticKITTI, while it improves with depth
on KITTI-360. These measurements reflect the computation unit: each ScoreLiDAR
step re-evaluates the full backbone, whereas LiTE advances the corresponding
teacher-interval span through VCLT inside one backbone pass.
Table~\ref{tab:distillation-steps-comparison} provides all measurements for
this comparison, retaining CD, JSD, EMD, and latency at each sampling depth.

\begin{table}[H]
\caption{Sampling-depth comparison with refinement between LiTE (ours) and
ScoreLiDAR on SemanticKITTI and KITTI-360. Each dataset reports CD, JSD-BEV,
EMD, and\rev{, on SemanticKITTI, end-to-end inference time including input
preprocessing and refinement (one NVIDIA H800, batch size 1)}. Each dataset uses its
stated evaluation split. Colors are assigned by global ranking over all rows
within each dataset and metric, with \textcolor{bestword}{pale blue},
\textcolor{secondword}{pale pink}, and \textcolor{thirdword}{cream} denoting
the best, second-best, and third-best values. ``--'' denotes an unavailable
metric.}
\label{tab:distillation-steps-comparison}
\centering
\footnotesize
\setlength{\tabcolsep}{2.4pt}
\definecolor{rankbest}{RGB}{217,238,240}
\definecolor{ranksecond}{RGB}{249,239,247}
\definecolor{rankthird}{RGB}{252,248,237}
\begin{tabular}{llrrrrrrr}
\toprule
& & \multicolumn{4}{c}{SemanticKITTI} & \multicolumn{3}{c}{KITTI-360} \\
Model & Steps & CD$\downarrow$ & JSD$\downarrow$ & EMD$\downarrow$ & Time (s)$\downarrow$ &
CD$\downarrow$ & JSD$\downarrow$ & EMD$\downarrow$ \\
\midrule
\multirow{4}{*}{LiTE (ours)} & 1 & 0.312 & 0.364 & 18.83 & \cellcolor{ranksecond}\rev{3.64} & \cellcolor{rankbest}0.350 & \cellcolor{rankbest}0.380 & \cellcolor{rankthird}17.92 \\
& 2 & \cellcolor{rankthird}0.288 & \cellcolor{rankbest}0.360 & \cellcolor{ranksecond}18.77 & \cellcolor{rankthird}\rev{3.73} & \cellcolor{ranksecond}0.360 & \cellcolor{ranksecond}0.382 & \cellcolor{rankbest}17.59 \\
& 4 & \cellcolor{ranksecond}0.283 & \cellcolor{ranksecond}0.361 & \cellcolor{rankbest}18.74 & \rev{4.02} & \cellcolor{rankthird}0.377 & \cellcolor{rankthird}0.388 & \cellcolor{ranksecond}17.69 \\
& 8 & \cellcolor{rankbest}0.275 & \cellcolor{rankthird}0.361 & \cellcolor{rankthird}18.80 & \rev{4.62} & 0.384 & \cellcolor{rankthird}0.388 & 17.95 \\
\midrule
\multirow{4}{*}{ScoreLiDAR~\citep{scorelidar}} & 1 & 0.548 & 0.384 & -- & \cellcolor{rankbest}\rev{3.62} & 0.750 & 0.478 & -- \\
& 2 & 0.403 & 0.379 & -- & \rev{3.94} & 0.525 & 0.457 & -- \\
& 4 & 0.326 & 0.386 & 23.98 & \rev{4.54} & 0.482 & 0.461 & 23.76 \\
& 8 & 0.342 & 0.399 & 23.26 & \rev{5.76} & 0.452 & 0.437 & 23.02 \\
\bottomrule
\end{tabular}
\end{table}

\rev{Across the matched rows, LiTE has lower CD than ScoreLiDAR on both
datasets, and its latency advantage grows with the sampling depth, since
ScoreLiDAR pays for each additional step with two more full-backbone
evaluations. Table~\ref{tab:matched-depth-latency} in Appendix~\ref{app:latency}
separates denoising from end-to-end time.}

\subsection{Effect of sampling depth and refinement}
The sampling sweep in Figure~\ref{fig:steps-trends}(b) sets the main
configuration. Raw SemanticKITTI CD improves up to four transitions and then
saturates: extending to ten nearly doubles \rev{denoising time} for only another 3.6\%
reduction, and JSD is already best at four. KITTI-360 raw quality changes
little with depth. We therefore adopt four transitions, which captures the
trajectory-level gain before the tradeoff turns unfavorable. Refinement improves
both point proximity and fine-scale occupancy, while its effect on EMD is
comparatively small. It therefore complements, rather than merely duplicates,
the effect of increasing the number of student transitions. All step counts on
both datasets use this same LiTE checkpoint and
evaluation protocol, so this separates changes due to sampling depth from
retraining or model selection; the raw and refined blocks also expose the
contribution of the reused refinement network.

\begin{table}[htbp]
\caption{Ablation of sampling steps and refinement for LiTE (ours) on
SemanticKITTI and KITTI-360. Each dataset reports CD, JSD-BEV, EMD, voxel IoU at
sizes 0.5, 0.2, and 0.1\,m, and inference time in seconds (\rev{sampling loop without input preprocessing,} including refinement
where enabled). Colors are assigned by global ranking over all ten rows within
each dataset and metric;
\textcolor{bestword}{pale blue}, \textcolor{secondword}{pale pink}, and
\textcolor{thirdword}{cream} denote the best, second-best, and third-best
values, respectively.}
\label{tab:ours-steps-ablation}
\centering
\fontsize{8}{10}\selectfont
\setlength{\tabcolsep}{1.5pt}
\definecolor{rankbest}{RGB}{217,238,240}
\definecolor{ranksecond}{RGB}{249,239,247}
\definecolor{rankthird}{RGB}{252,248,237}
\begin{tabular}{llrrrrrrr@{\hspace{5pt}}rrrrrrr}
\toprule
\multicolumn{2}{c}{} & \multicolumn{7}{c}{SemanticKITTI} & \multicolumn{7}{c}{KITTI-360} \\
\cmidrule(lr){3-9}\cmidrule(lr){10-16}
Refinement & Steps & CD$\downarrow$ & JSD$\downarrow$ & EMD$\downarrow$ &
\multicolumn{3}{c}{Voxel IoU$\uparrow$} & Time$\downarrow$ &
CD$\downarrow$ & JSD$\downarrow$ & EMD$\downarrow$ &
\multicolumn{3}{c}{Voxel IoU$\uparrow$} & Time$\downarrow$ \\
\cmidrule(lr){6-8}\cmidrule(lr){13-15}
& & & & & 0.5 & 0.2 & 0.1 & & & & & 0.5 & 0.2 & 0.1 & \\
\midrule
& 1 & 0.403 & 0.408 & 18.82 & 33.41 & 14.46 & 3.64 & \cellcolor{rankbest}0.578 & 0.443 & 0.410 & 17.85 & 31.76 & 12.14 & 2.79 & \cellcolor{rankbest}0.598 \\
& 2 & 0.377 & 0.403 & 18.78 & 35.19 & 16.64 & 4.54 & \cellcolor{ranksecond}0.671 & 0.441 & 0.407 & \cellcolor{rankthird}17.61 & \cellcolor{rankthird}32.02 & 13.10 & 3.18 & \cellcolor{rankthird}0.692 \\
& 4 & 0.359 & 0.395 & \cellcolor{rankbest}18.71 & 34.82 & 17.19 & 4.93 & 0.962 & 0.447 & 0.407 & \cellcolor{rankbest}17.55 & 31.03 & 12.91 & 3.29 & 0.983 \\
& 8 & 0.350 & 0.400 & 18.76 & 33.92 & 17.18 & 5.19 & 1.572 & 0.450 & 0.409 & 17.85 & 30.66 & 13.22 & 3.41 & 1.631 \\
& 10 & 0.346 & 0.400 & 18.75 & 33.79 & 17.02 & 5.06 & 1.902 & 0.449 & 0.410 & 17.90 & 30.93 & 13.16 & 3.26 & 1.968 \\
\midrule
$\checkmark$ & 1 & 0.312 & 0.364 & 18.83 & 33.75 & 22.82 & 10.04 & \cellcolor{rankthird}0.673 & \cellcolor{rankbest}0.350 & \cellcolor{rankbest}0.380 & 17.92 & \cellcolor{ranksecond}32.83 & \cellcolor{ranksecond}21.10 & 8.10 & \cellcolor{ranksecond}0.691 \\
$\checkmark$ & 2 & 0.288 & \cellcolor{rankbest}0.360 & 18.77 & \cellcolor{rankbest}37.93 & \cellcolor{rankbest}26.89 & 13.21 & 0.760 & \cellcolor{ranksecond}0.360 & \cellcolor{ranksecond}0.382 & \cellcolor{ranksecond}17.59 & \cellcolor{rankbest}33.39 & \cellcolor{rankbest}22.36 & \cellcolor{rankbest}9.35 & 0.781 \\
$\checkmark$ & 4 & \cellcolor{rankthird}0.283 & \cellcolor{ranksecond}0.361 & \cellcolor{rankthird}18.74 & \cellcolor{ranksecond}36.82 & \cellcolor{ranksecond}25.81 & \cellcolor{rankbest}13.67 & 1.045 & \cellcolor{rankthird}0.377 & 0.388 & 17.69 & 31.93 & \cellcolor{rankthird}20.92 & 9.18 & 1.068 \\
$\checkmark$ & 8 & \cellcolor{ranksecond}0.275 & \cellcolor{rankthird}0.361 & 18.80 & \cellcolor{rankthird}36.43 & \cellcolor{rankthird}25.00 & \cellcolor{ranksecond}13.54 & 1.649 & 0.384 & 0.388 & 17.95 & 31.28 & 20.38 & \cellcolor{ranksecond}9.34 & 1.718 \\
$\checkmark$ & 10 & \cellcolor{rankbest}0.271 & 0.361 & \cellcolor{ranksecond}18.72 & 36.33 & 24.91 & \cellcolor{rankthird}13.43 & 1.981 & 0.382 & \cellcolor{rankthird}0.387 & 17.96 & 31.60 & 20.41 & \cellcolor{rankthird}9.22 & 2.053 \\
\bottomrule
\end{tabular}
\end{table}

The complete sweep confirms that refinement supplies a substantial occupancy
gain at every depth, whereas increasing the number of transitions mainly
improves CD until the four-transition regime and then saturates. This is the
quality--cost trade-off used for the main configuration.

Table~\ref{tab:diffusion-flow-time-comparison} reports the quality and
latency of the main configurations, and Figure~\ref{fig:steps-trends}(b)
visualizes the wider sampling sweep.

\begin{table}[H]
\caption{Quality and inference latency on SemanticKITTI. JSD denotes
JSD-BEV. $\dagger$ marks refined outputs. LiDiff, LiDPM, ScoreLiDAR, and LiTE
use 50, 20, 8, and 4 sampling steps, respectively. \rev{Time is the
end-to-end per-frame time in seconds on one NVIDIA H800 with batch size 1,
including input preprocessing;} refined rows include the refiner pass. Within each block,
\textcolor{bestword}{pale blue} and \textcolor{secondword}{pale pink} cells
indicate the best and second-best value in each metric, respectively.}
\label{tab:diffusion-flow-time-comparison}
\centering
\footnotesize
\setlength{\tabcolsep}{3.1pt}
\definecolor{rankbest}{RGB}{217,238,240}
\definecolor{ranksecond}{RGB}{249,239,247}
\definecolor{rankthird}{RGB}{252,248,237}
\begin{tabular}{lrrrrrrr}
\toprule
Method & CD$\downarrow$ & JSD$\downarrow$ & EMD$\downarrow$ &
\multicolumn{3}{c}{Voxel IoU$\uparrow$} & Time$\downarrow$ \\
\cmidrule(lr){5-7}
& & & & 0.5 & 0.2 & 0.1 & \\
\midrule
LiDiff~\citep{lidiff} & 0.434 & 0.444 & \cellcolor{ranksecond}22.15 & 31.50 & 16.80 & 4.70 & \rev{17.71} \\
LiDPM~\citep{lidpm} & 0.446 & 0.440 & 22.64 & \cellcolor{ranksecond}34.10 & \cellcolor{rankbest}19.50 & \cellcolor{rankbest}6.30 & \rev{12.35} \\
ScoreLiDAR~\citep{scorelidar} & \cellcolor{ranksecond}0.406 & \cellcolor{ranksecond}0.425 & 23.14 & 33.65 & 13.11 & 3.26 & \cellcolor{ranksecond}\rev{5.67} \\
LiTE (ours) & \cellcolor{rankbest}0.359 & \cellcolor{rankbest}0.395 & \cellcolor{rankbest}18.71 & \cellcolor{rankbest}34.82 & \cellcolor{ranksecond}17.19 & \cellcolor{ranksecond}4.93 & \cellcolor{rankbest}\rev{3.93} \\
\midrule
LiDiff\textsuperscript{\ensuremath{\dagger}}~\citep{lidiff} & 0.375 & 0.416 & \cellcolor{ranksecond}23.16 & 32.40 & 23.00 & 13.40 & \rev{17.80} \\
LiDPM\textsuperscript{\ensuremath{\dagger}}~\citep{lidpm} & 0.377 & 0.403 & 23.47 & 36.60 & \cellcolor{ranksecond}25.80 & \cellcolor{rankbest}14.90 & \rev{12.45} \\
ScoreLiDAR\textsuperscript{\ensuremath{\dagger}}~\citep{scorelidar} & \cellcolor{ranksecond}0.342 & \cellcolor{ranksecond}0.399 & 23.26 & \cellcolor{rankbest}37.37 & 23.45 & 10.76 & \cellcolor{ranksecond}\rev{5.76} \\
LiTE (ours)\textsuperscript{\ensuremath{\dagger}} & \cellcolor{rankbest}0.283 & \cellcolor{rankbest}0.361 & \cellcolor{rankbest}18.74 & \cellcolor{ranksecond}36.82 & \cellcolor{rankbest}25.81 & \cellcolor{ranksecond}13.67 & \cellcolor{rankbest}\rev{4.02} \\
\bottomrule
\end{tabular}
\end{table}

The main comparison shows that LiTE has the best raw and refined CD, EMD, and
latency among the listed methods, while retaining competitive voxel occupancy.
\rev{All times in this table are end-to-end and include the same input
preprocessing; Table~\ref{tab:latency-breakdown} separates denoising time.}
The refined block preserves this ordering and adds the largest gain at the
finer voxel scales.

\subsection{Isolated conditioning cost}
To characterize the cost of local conditioning, we separately profile the
corresponding components in LiTE and ScoreLiDAR; the measurements are
summarized in Table~\ref{tab:local-conditioning-latency}. Let $S$ be the
number of outer transitions and $L_s$ the number of teacher intervals assigned
to transition $s$. The full LiTE rollout cost decomposes as
\begin{equation}
T_{\mathrm{LiTE}}(S)\approx S\,C_{\mathrm{backbone}}
 +\left(\sum_{s=1}^{S}L_s\right)C_{\mathrm{micro}}+C_{\mathrm{fixed}},
\qquad \sum_{s=1}^{S}L_s=M,
\label{eq:lite-cost-decomposition}
\end{equation}
where $C_{\mathrm{backbone}}$ is one encoder-decoder evaluation,
$C_{\mathrm{micro}}$ is one VCLT micro-step, and $C_{\mathrm{fixed}}$ collects
setup overhead. The fixed interval budget $M$ means that changing $S$ only
repartitions the same teacher-aligned VCLT micro-steps; the table profiles the
local-conditioning component rather than attributing the full rollout
difference to architecture alone. The small difference between the two LiTE
measurements comes from per-transition overhead, while ScoreLiDAR repeats its
conditioning branches at every sampling step. \rev{The ScoreLiDAR figure
includes both guidance passes; end-to-end latency is reported in
Table~\ref{tab:latency-breakdown}.}

\begin{table}[!h]
\centering
\small
\setlength{\tabcolsep}{4pt}
\caption{Local-conditioning cost for LiTE and ScoreLiDAR\rev{, isolating only the local-conditioning operators. The ScoreLiDAR figure includes both guidance passes; end-to-end latency is given in Table~\ref{tab:latency-breakdown}}.}
\label{tab:local-conditioning-latency}
\begin{tabular}{llc}
\toprule
Model & Configuration & Time (s) \\
\midrule
LiTE & 4 transitions (main configuration) & 0.331 \\
LiTE & 8 transitions (matched to ScoreLiDAR) & 0.339 \\
ScoreLiDAR & 8-step & 0.990 \\
\bottomrule
\end{tabular}
\vspace{-10pt}
\end{table}

\section{Complete Structural Ablation Results}
\label{app:structural-ablation}

The main text isolates the structural supervision on the trajectory-consistency
formulation, but the completion gain could come either from that formulation or
from the terminal structural supervision. To separate the two,
Table~\ref{tab:full-structural-ablation} reports all six metrics for both the
trajectory-consistency and direct-path formulations, each evaluated with no
additional structural constraints, voxel constraints, geometry constraints, or
both, at four sampling steps, with raw and refined results reported separately.

On the trajectory-consistency formulation, voxel or geometry constraints alone
improve only marginally over no constraints, as raw CD stays at 0.364 against
0.367 and refined CD at 0.290 against 0.292. Adding both produces a clear
gain, lowering raw CD to 0.359 and refined CD to 0.283 while raising 0.2\,m IoU
from 24.02 to 25.81. The two families therefore cover complementary aspects of
the terminal geometry, and their combination gives the strongest CD and
occupancy. The larger relative occupancy gains than CD gains in
Figure~\ref{fig:constraint-contribution}(a) are consistent with this
supervision targeting spatial support and local geometry.

We add a direct-path comparison formulation that predicts the destination
displacement directly, $X+\Delta_\theta(X,t,s;P)$, and is trained by direct
teacher endpoint supervision, without the EMA endpoint agreement across
starting states. Both formulations share the same network, the same four
transitions, and the same four constraint settings, so the transition objective
is the controlled variable. Structural supervision helps in both cases, so its
benefit is not tied to the transition formulation: with voxel and geometry
constraints, refined CD falls from 0.292 to 0.283 for trajectory consistency
and from 0.473 to 0.385 for the direct path. The two formulations nevertheless
remain far apart, with trajectory consistency leading by 0.385 versus 0.283
refined CD and 9.60 points of 0.2\,m IoU once both constraints are active. The
transition formulation is therefore the main source of completion quality, and
structural supervision is complementary rather than a substitute. The direct
path also depends on the two constraint families together: voxel or geometry
alone leaves its raw CD nearly unchanged (0.524 to 0.512 and 0.522), whereas
combining them lowers it to 0.434.

Figure~\ref{fig:constraint-contribution}(a) uses the unrounded measurements to
compute relative changes, with each output stage compared against its own
baseline without either constraint family.

\begin{table}[htbp]
\caption{Complete structural ablations on SemanticKITTI at four steps.
\textcolor{bestword}{Pale blue}, \textcolor{secondword}{pale pink}, and
\textcolor{thirdword}{cream} mark the three best values per metric across all
16 outputs; ties share a color. The trajectory-consistency block matches
Table~\ref{tab:big-ablation}.}
\label{tab:full-structural-ablation}
\centering
\footnotesize
\setlength{\tabcolsep}{3pt}
\definecolor{rankbest}{RGB}{217,238,240}
\definecolor{ranksecond}{RGB}{249,239,247}
\definecolor{rankthird}{RGB}{252,248,237}
\begin{tabular}{llrrrrrr}
\toprule
Constraints & Output & CD$\downarrow$ & JSD$\downarrow$ & EMD$\downarrow$ & IoU$_{0.5}\uparrow$ & IoU$_{0.2}\uparrow$ & IoU$_{0.1}\uparrow$ \\
\midrule
\multicolumn{8}{l}{\textit{Trajectory consistency}} \\
\multirow{2}{*}{None} & Raw & 0.367 & 0.397 & 18.74 & 33.30 & 15.99 & 4.61 \\
 & Refined & \cellcolor{rankthird}0.292 & \cellcolor{rankthird}0.363 & \cellcolor{ranksecond}18.71 & \cellcolor{rankthird}35.34 & \cellcolor{rankthird}24.02 & \cellcolor{rankthird}12.51 \\
\multirow{2}{*}{Voxel} & Raw & 0.364 & 0.396 & \cellcolor{ranksecond}18.71 & 33.69 & 16.43 & 4.74 \\
 & Refined & \cellcolor{ranksecond}0.290 & \cellcolor{ranksecond}0.362 & \cellcolor{rankbest}18.70 & \cellcolor{ranksecond}35.59 & \cellcolor{ranksecond}24.42 & \cellcolor{ranksecond}12.81 \\
\multirow{2}{*}{Geometry} & Raw & 0.364 & 0.396 & 18.75 & 33.71 & 16.44 & 4.74 \\
 & Refined & \cellcolor{ranksecond}0.290 & \cellcolor{ranksecond}0.362 & \cellcolor{rankthird}18.73 & \cellcolor{ranksecond}35.59 & \cellcolor{ranksecond}24.42 & \cellcolor{ranksecond}12.81 \\
\multirow{2}{*}{Voxel + Geometry} & Raw & 0.359 & 0.395 & \cellcolor{ranksecond}18.71 & 34.82 & 17.19 & 4.93 \\
 & Refined & \cellcolor{rankbest}0.283 & \cellcolor{rankbest}0.361 & 18.74 & \cellcolor{rankbest}36.82 & \cellcolor{rankbest}25.81 & \cellcolor{rankbest}13.67 \\
\midrule
\multicolumn{8}{l}{\textit{Direct path}} \\
\multirow{2}{*}{None} & Raw & 0.524 & 0.396 & 18.95 & 27.54 & 13.43 & 4.10 \\
 & Refined & 0.473 & 0.374 & 18.98 & 27.36 & 15.72 & 7.94 \\
\multirow{2}{*}{Voxel} & Raw & 0.512 & 0.395 & 18.97 & 27.92 & 13.74 & 4.13 \\
 & Refined & 0.460 & 0.373 & 18.97 & 27.57 & 16.07 & 8.18 \\
\multirow{2}{*}{Geometry} & Raw & 0.522 & 0.395 & 19.00 & 27.93 & 13.73 & 4.13 \\
 & Refined & 0.470 & 0.373 & 18.98 & 27.61 & 16.09 & 8.18 \\
\multirow{2}{*}{Voxel + Geometry} & Raw & 0.434 & 0.390 & 18.88 & 28.11 & 13.99 & 4.34 \\
 & Refined & 0.385 & 0.366 & 18.88 & 28.08 & 16.21 & 8.31 \\
\bottomrule
\end{tabular}
\end{table}

\section{\rev{Latency Protocol and Deployment}}
\label{app:latency}
\rev{All latencies use one NVIDIA H800 per frame with batch size 1 and
\texttt{torch.cuda.synchronize()} before and after every timed segment. The
baseline times are single synchronized runs without a separate warm-up pass,
and LiTE's denoising time is the per-frame mean over SemanticKITTI sequence 08.
The end-to-end time covers label and range filtering, CPU farthest point
sampling to 18,000 input points, host-to-GPU transfer and sparse tensor
construction, the sampling loop, and post-processing; reading the scan from
disk is excluded. The shared LiDiff refiner adds 0.09\,s for every method and
is reported separately. LiTE and ScoreLiDAR use matched backbones (33.70\,M
and 32.67\,M parameters with the same condition encoder; VCLT adds 0.30\,M) and
the same input and output point counts. LiDPM's official preprocessing runs
farthest point sampling twice, which explains its longer preprocessing in
Table~\ref{tab:latency-breakdown}.}

\rev{Table~\ref{tab:matched-depth-latency} compares LiTE and ScoreLiDAR at
matched depths. The denoising speedup grows with depth because ScoreLiDAR runs
two full-backbone passes per step, whereas the VCLT micro-steps of LiTE add a
roughly fixed cost; at one step the two are on par. The CPU preprocessing
inherited from the LiDiff protocol accounts for 2.97\,s of LiTE's 3.93\,s
end-to-end time; reducing it requires training with a cheaper input sampler.}

\begin{table}[!t]
\revon
\caption{Denoising and end-to-end latency (seconds) at matched sampling depths
on SemanticKITTI, with the same preprocessing on both sides (one NVIDIA H800,
batch size 1), together with refined CD.}
\label{tab:matched-depth-latency}
\centering
\footnotesize
\setlength{\tabcolsep}{4pt}
\begin{tabular}{lrrrr}
\toprule
Steps & 1 & 2 & 4 & 8 \\
\midrule
ScoreLiDAR denoising / total & 0.55 / 3.52 & 0.87 / 3.84 & 1.46 / 4.43 & 2.70 / 5.67 \\
LiTE denoising / total & 0.58 / 3.55 & 0.67 / 3.64 & 0.96 / 3.93 & 1.57 / 4.54 \\
Denoising speedup & 0.9$\times$ & 1.3$\times$ & 1.5$\times$ & 1.7$\times$ \\
\midrule
ScoreLiDAR / LiTE CD$^\dagger$ & 0.548 / 0.312 & 0.403 / 0.288 & 0.326 / 0.283 & 0.342 / 0.275 \\
\bottomrule
\end{tabular}
\end{table}

\section{\rev{Comparison with Recent Methods}}
\label{app:recent-methods}
\rev{Table~\ref{tab:distillation-config} lists the inference configurations of
the diffusion teacher and the distillation methods. ScoreLiDAR and
Distillation-DPO run a conditional
and an unconditional pass at each of their eight steps and re-encode the
condition at every evaluation, whereas LiTE runs one pass per transition and
encodes the condition once per transition. Both distillation baselines use
the same LiDiff teacher, evaluation protocol, and refiner as LiTE.}

\begin{table}[!t]
\revon
\caption{Inference configurations of the diffusion teacher and distillation
methods, taken from the official code.}
\label{tab:distillation-config}
\centering
\footnotesize
\setlength{\tabcolsep}{4pt}
\resizebox{\linewidth}{!}{%
\begin{tabular}{lrcrrl}
\toprule
Method & Steps & CFG & Backbone evals & Params (M) & Conditioning features \\
\midrule
LiDiff~\citep{lidiff} & 50 & $w=6.0$ & 100 & 32.67 & re-encoded at every evaluation \\
ScoreLiDAR~\citep{scorelidar} & 8 & $w=3.5$ & 16 & 32.67 & re-encoded at every evaluation \\
Distillation-DPO~\citep{distillationdpo} & 8 & $w=3.5$ & 16 & 32.67 & re-encoded at every evaluation \\
LiTE (ours) & 4 & none & 4 & 33.70 & encoded once per transition \\
\bottomrule
\end{tabular}}
\end{table}

\rev{Table~\ref{tab:paradigm-comparison} in the main text groups recent
methods by paradigm. We also evaluated the public weights of LiNeXt,
RapidLiDAR, and LiFlow under our protocol with a shared refiner, which
confirms the ordering reported in their papers and provides IoU for
RapidLiDAR. LiNeXt and RapidLiDAR directly optimize endpoint reconstruction
with ground-truth Chamfer supervision and outperform LiTE in absolute accuracy
and speed. LiFlow learns a new flow-matching generator whose objective includes
a Chamfer term, which is consistent with its lower CD. To test whether
trajectory distillation extends beyond diffusion, we trained LiTE with the
official LiFlow model as the teacher, constructing trajectories from its Euler
integration and keeping the remaining training settings. The resulting
four-step student improves upon its teacher on all refined metrics while
reducing generation latency from 2.83\,s to 0.97\,s on one H800.}

\section{\rev{Isolation Ablations}}
\label{app:isolation-ablation}
\rev{The ablations in the main text replace groups of components at once.
Table~\ref{tab:isolation-ablation} therefore changes a single factor relative
to the full model A0, with the backbone and inference protocol fixed, and adds
two seeds of the full model (F1, F2) to indicate the noise level. Group B
separates the transition parameterization from EMA agreement, which are mixed
in Table~\ref{tab:big-ablation}; group C removes the intermediate teacher-state
supervision or reduces the internal evolution to one update; group D removes
one VCLT component at a time; and group E removes individual supervision terms.}

\begin{table}[!t]
\revon
\caption{Single-factor isolation ablations on SemanticKITTI at four steps
($\dagger$: refined). Each row changes one factor relative to the full model
A0; F1 and F2 repeat A0 with different seeds. All variants have 33.70\,M
parameters except C4 (33.59\,M) and D6 (33.40\,M).
\textcolor{bestword}{Pale blue}, \textcolor{secondword}{pale pink}, and
\textcolor{thirdword}{cream} mark the three best values per metric across all
rows; ties share a color.}
\label{tab:isolation-ablation}
\centering
\footnotesize
\setlength{\tabcolsep}{3pt}
\definecolor{rankbest}{RGB}{217,238,240}
\definecolor{ranksecond}{RGB}{249,239,247}
\definecolor{rankthird}{RGB}{252,248,237}
\begin{tabular}{llrrrrrr}
\toprule
ID & Variant & CD$\downarrow$ & CD$^\dagger\downarrow$ & JSD$^\dagger\downarrow$ &
\multicolumn{3}{c}{IoU$^\dagger\uparrow$} \\
\cmidrule(lr){6-8}
& & & & & 0.5 & 0.2 & 0.1 \\
\midrule
A0 & Full LiTE & \cellcolor{ranksecond}0.359 & \cellcolor{rankthird}0.283 & \cellcolor{ranksecond}0.361 & \cellcolor{ranksecond}36.82 & 25.81 & \cellcolor{rankthird}13.67 \\
F1 & Full LiTE, seed 1 & 0.361 & \cellcolor{ranksecond}0.281 & \cellcolor{rankbest}0.359 & \cellcolor{rankbest}37.13 & \cellcolor{rankthird}26.03 & \cellcolor{ranksecond}14.02 \\
F2 & Full LiTE, seed 2 & \cellcolor{rankbest}0.357 & \cellcolor{rankbest}0.279 & \cellcolor{rankthird}0.363 & 36.52 & \cellcolor{rankbest}27.65 & \cellcolor{rankbest}14.31 \\
\midrule
\multicolumn{8}{l}{\textit{Parameterization $\times$ EMA agreement}} \\
B1 & Direct, w/o EMA agreement & 0.434 & 0.385 & 0.366 & 28.08 & 16.21 & 8.31 \\
B2 & Direct, w/ EMA agreement & 0.421 & 0.362 & 0.368 & 29.83 & 17.13 & 9.12 \\
B3 & CTM, w/o EMA agreement & 0.374 & 0.296 & \cellcolor{rankthird}0.363 & 36.72 & 25.93 & 13.62 \\
\midrule
\multicolumn{8}{l}{\textit{Intermediate supervision and recurrent depth}} \\
C1 & w/o intermediate teacher-state supervision & 0.518 & 0.473 & 0.396 & 24.73 & 12.35 & 6.74 \\
C3 & One latent update per transition & 0.453 & 0.417 & 0.384 & 27.37 & 13.92 & 7.34 \\
C4 & w/o VCLT (Radius Attention) & 0.374 & 0.295 & \cellcolor{rankthird}0.363 & 35.60 & 22.89 & 10.81 \\
\midrule
\multicolumn{8}{l}{\textit{VCLT components}} \\
D1 & w/o visibility routing & 0.369 & 0.291 & 0.364 & \cellcolor{rankthird}36.74 & 25.63 & 12.46 \\
D2 & Frozen candidates & 0.370 & 0.287 & 0.367 & 36.53 & 25.74 & 13.02 \\
D3 & w/o global motion $g$ & 0.368 & 0.293 & 0.371 & 36.71 & 25.77 & 12.63 \\
D4 & GRU $\rightarrow$ parameter-matched MLP & 0.412 & 0.364 & 0.381 & 32.69 & 23.23 & 11.09 \\
D5 & w/o $\mathcal{L}_{\mathrm{freespace}}$ & \cellcolor{rankthird}0.360 & 0.306 & 0.379 & 34.67 & 25.56 & 12.69 \\
D6 & w/o VCLT (Closest Point) & 0.376 & 0.311 & \cellcolor{rankthird}0.363 & 34.43 & 22.17 & 11.28 \\
\midrule
\multicolumn{8}{l}{\textit{Supervision terms}} \\
E2 & w/o $\mathcal{L}_{\mathrm{teacher}}$ & 0.486 & 0.452 & 0.388 & 27.24 & 13.57 & 6.98 \\
E6 & w/o $\mathcal{L}_{\mathrm{structure}}$ & 0.367 & 0.292 & \cellcolor{rankthird}0.363 & 35.34 & 24.02 & 12.51 \\
E7 & Minimal ($\mathcal{L}_{\mathrm{agreement}}{+}\mathcal{L}_{\mathrm{teacher}}{+}\mathcal{L}_{\mathrm{position}}$) & 0.397 & 0.343 & 0.376 & 32.36 & \cellcolor{ranksecond}26.28 & 12.17 \\
\bottomrule
\end{tabular}
\end{table}

\rev{Four conclusions follow. First, teacher-aligned intermediate supervision
is the main source of the gain: C1 keeps the architecture, micro-steps,
parameters, and compute of the full model, yet refined CD rises from 0.283 to
0.473, and C3 reaches only 0.417. Second, the parameterization drives the gap
in Table~\ref{tab:big-ablation} (B3 versus B1: 0.296 versus 0.385), and EMA
agreement adds a smaller gain under both parameterizations. Third, every VCLT
component moves the results outside the seed range (0.279--0.283); GRU
history (D4) and free-space supervision (D5) matter most, and visibility
routing (D1) has a smaller but consistent effect. Fourth, the structural
losses can be dropped at little cost (E6), whereas removing
$\mathcal{L}_{\mathrm{teacher}}$ (E2) or using the minimal configuration (E7)
is clearly worse.}

\section{Matching Baselines}
\label{app:matching-baselines}

To make the matching comparison reproducible, this appendix defines the two
conditioning alternatives evaluated in Table~\ref{tab:matching-ablation} and
Figure~\ref{fig:constraint-contribution}(b). Both use a sparse U-Net to predict
the student transition, with separate embeddings of the starting and
destination times, so the comparison concerns how partial-scan features
condition this prediction. Neither alternative performs the micro-step
query-coordinate updates or sensor-ray routing of VCLT.

\subsection{Closest Point Matching}

We first ask whether a single nearest observation is sufficient conditioning
for the distilled transition. Let $q_i$ be a query location at a U-Net stage
and let $\{(p_j,f_j)\}$ denote the encoded partial-scan locations and features.
Closest Point selects the spatially nearest encoded observation,
\begin{equation}
  j^*(i)=\arg\min_j\|q_i-p_j\|_2^2,
  \qquad c_i=f_{j^*(i)}.
\end{equation}
The selected feature is transformed by a learned multilayer perceptron and
concatenated with the two time embeddings. A second perceptron maps this
concatenation to a channel-wise modulation vector, which multiplies the query
features before the next encoder or decoder stage. Thus, conditioning depends
on both the observed geometry and the requested transition interval.

Matching is evaluated at the sparse query locations of each stage. It is not
a single index shared across all U-Net resolutions, nor does it update the
query coordinates through intermediate teacher states. Each lookup returns
one feature, without attention over multiple observations or ray-class
selection.

\subsection{Radius Attention Matching}

We next test whether aggregating a broader neighborhood, rather than routing a
single match by visibility, is sufficient. Radius Attention replaces
nearest-observation conditioning with a residual cross-attention module at the
deepest encoder stage. Queries are obtained
from the current query feature concatenated with the starting and destination
time embeddings; keys and values are linear projections of partial-scan
features at the corresponding encoder scale. The module uses four attention
heads and a total projection dimension of 128, giving 32 channels per head.
The nearest-point conditioning branches are disabled in this baseline.

For query $q_i$, first retrieve up to 64 nearest partial-scan locations.
Retain those within an interval-span-dependent radius $r(g)$, where $g$ is the
number of teacher intervals spanned by the transition and hence its VCLT
micro-steps. To avoid an empty or
very small neighborhood, always retain the eight nearest candidates, or all
available candidates when fewer than eight exist. Consequently, this fallback
can admit points outside the nominal radius. Writing the resulting candidate
set as $\mathcal N_i(g)$, a single attention head computes
\begin{equation}
  \alpha_{ij}=
  \frac{\exp(Q_i^\top K_j/\sqrt{32})}
       {\sum_{k\in\mathcal N_i(g)}\exp(Q_i^\top K_k/\sqrt{32})},
  \qquad
  a_i=\sum_{j\in\mathcal N_i(g)}\alpha_{ij}V_j.
\end{equation}
The four head outputs are concatenated, projected to the query-feature
dimension, and added residually. The attention weights aggregate features;
they do not directly displace query coordinates.

The radius is calibrated from teacher-particle displacement statistics.
At each tabulated interval span, it equals the 95th percentile of displacement
plus $0.5\,\mathrm{m}$; intermediate spans use linear interpolation. The
calibration uses spans $1,3,5,12,13,25,50$. For example, the radii are
approximately $0.730\,\mathrm{m}$ at span 1, $3.525\,\mathrm{m}$ at span 13,
and $10.833\,\mathrm{m}$ at span 50.
Distances for candidate selection are expressed in metric coordinates.
The optional distance-based visibility gate is disabled in the evaluated
configuration, and no sensor-ray classes enter this attention operation.

\subsection{Full matching and visibility results}
VCLT conditions the transition on deep features that are re-matched as the
trajectory evolves, so a natural concern is that any deeper matcher, rather
than visibility conditioning in particular, could explain the gain. We
therefore compare against two alternatives: Closest Point retrieves the
nearest scan feature at each U-Net stage, and Radius Attention aggregates an
interval-span-dependent neighborhood at the deepest stage. Either replacement worsens
raw and refined CD (Table~\ref{tab:matching-ablation}a), with a refined
0.1\,m IoU deficit exceeding two points. Nearly identical raw JSD for VCLT and
Radius Attention suggests that the benefit concerns local support. This
comparison tests VCLT as a whole, not its transport and routing components
independently.

Aggregate metrics cannot show whether visibility routing helps where it is
meant to, namely near surfaces and behind occluded returns, so we break the
local error down by source ray class using source-assigned sampled ground
truth (Table~\ref{tab:router-class-matrix}b). VCLT gives the lowest local CD
on surfaces and occluded regions and the lowest JSD in all classes
(Figure~\ref{fig:constraint-contribution}b), whereas Radius Attention has
lower free-space CD. The regional gains near surfaces and behind returns are
therefore consistent with visibility-dependent conditioning rather than with
a uniformly stronger matcher.

\paragraph{Scope of the comparison.}
Closest Point provides a single spatial correspondence at each conditioning
stage; Radius Attention aggregates a broader, interval-span-dependent neighborhood at
the deepest encoder stage. VCLT instead refreshes correspondences as queries
move and routes their influence using sensor-ray visibility. Table~\ref{tab:matching-ablation}(a)
reports the resulting full-scene quality before and after refinement, while
Table~\ref{tab:router-class-matrix}(b) uses the same source-class diagnostic
for all three alternatives. These are comparisons of complete conditioning
designs, including their placement and aggregation rules; they do not isolate
the independent effects of latent transport and routing.

\section{More Visual Results}
\label{app:more-visuals}

\begin{figure}[H]
  \centering
  \includegraphics[width=0.88\linewidth]{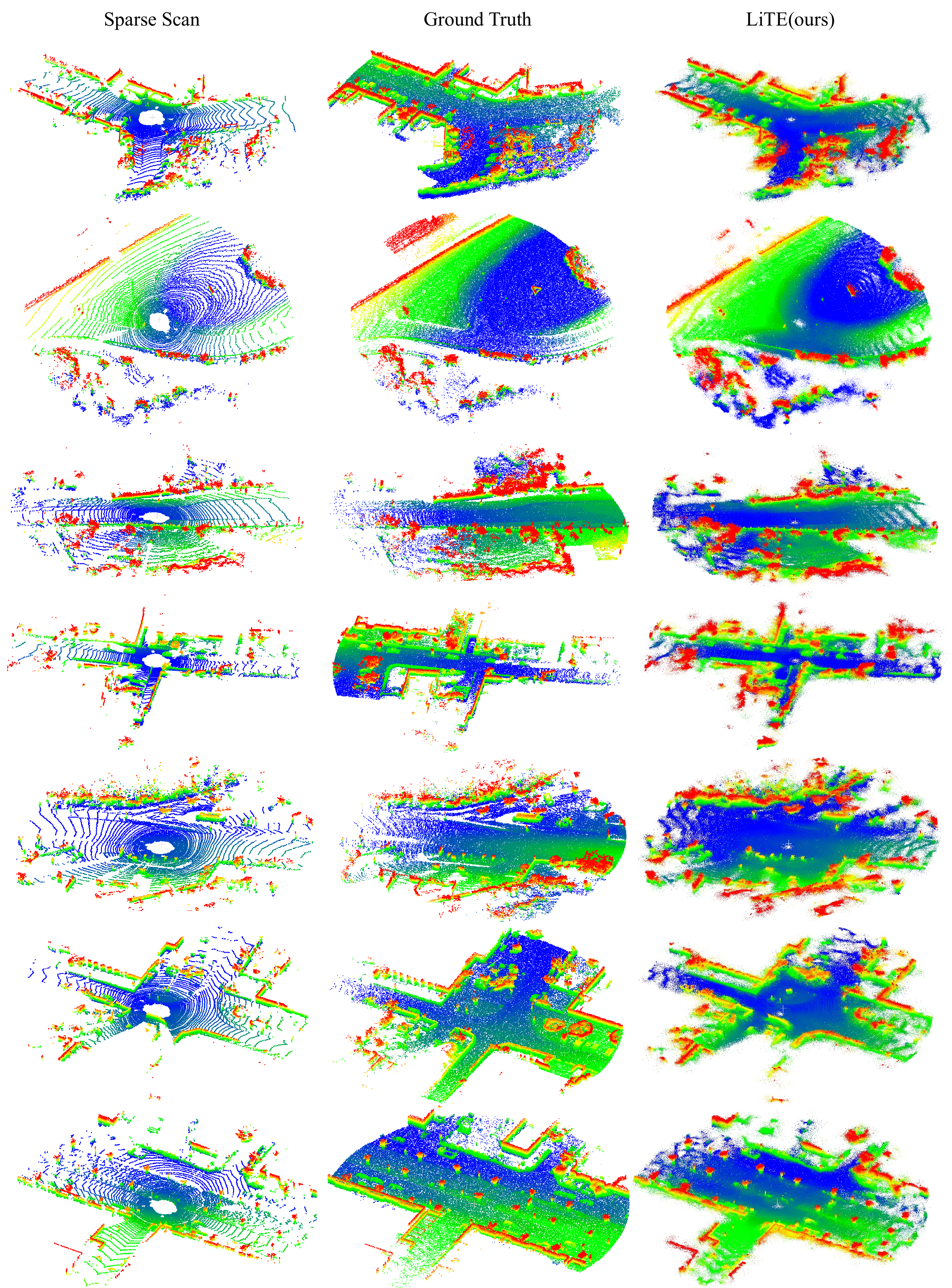}
  \caption{Additional qualitative completion results. Each row compares a
  sparse scan, the complete ground truth, and the LiTE completion.}
  \label{fig:appendix-visuals}
\end{figure}

Figure~\ref{fig:appendix-visuals} shows additional qualitative completions
from SemanticKITTI. We select one frame from each of sequences 00, 01, 02,
03, 04, 05, and 06, giving seven scenes that cover different road layouts,
building arrangements, vegetation patterns, and degrees of scan sparsity.
These are held-out frames: although their sequence IDs overlap with the
training sequences, none of the selected frames is included in the training
subset.
Each row corresponds to one selected frame, while the three columns show the
same scene as the sparse input scan, the complete ground truth, and the LiTE
prediction, respectively. The input scans retain the characteristic scan-line
structure and leave substantial regions unobserved; the ground-truth columns
show the target scene support used for comparison.

Across these examples, LiTE extends the observed surfaces into the missing
parts of the scene while preserving the dominant road and building geometry.
The predictions recover broad planar regions, roadside structures, and the
overall spatial arrangement of the visible scene. Fine details remain more
variable in heavily occluded or weakly observed regions, but the completions
retain coherent large-scale structure rather than simply copying the visible
scan.

\section{Code and Model Release}
\label{app:code-release}

The implementation and the released model checkpoint are available at
the following URL:

\begin{center}
\small
\url{https://github.com/Chandery/LiTE-LiDAR-Trajectory-Evolution}
\end{center}

\end{document}